\documentclass[10pt,twocolumn,letterpaper]{article}
\PassOptionsToPackage{table}{xcolor}
\usepackage[pagenumbers]{cvpr}
\usepackage{multirow}
\usepackage{makecell}
\usepackage{algorithm}
\usepackage{algorithmic}
\usepackage{placeins}
\definecolor{cvprblue}{rgb}{0.21,0.49,0.74}
\usepackage[pagebackref,breaklinks,colorlinks,allcolors=cvprblue]{hyperref}

\title{RoboAct-WorldVLA: Reinforcing Action Generation with a Latent Action-Understanding World Model}
\newcommand{\AuthorNames}{Zhiyuan Zhang, Jiaming Liang, Yuxin He, Junyu Shi, Zhengjie Zhang, Yong Sun, Yiqin MA, Danqi Yan, Linzhu Yue, Qiang Nie}
\author{%
  Zhiyuan Zhang\textsuperscript{1}\quad
  Jiaming Liang\textsuperscript{1}\quad
  Yuxin He\textsuperscript{1}\quad
  Junyu Shi\textsuperscript{1}\quad
  Zhengjie Zhang\textsuperscript{1}\\
  Yong Sun\textsuperscript{1}\quad
  Yiqin MA\textsuperscript{1}\quad
  Danqi Yan\textsuperscript{1}\quad
  Linzhu Yue\textsuperscript{2}\quad
  Qiang Nie\textsuperscript{1,}\thanks{Corresponding author.}\\[2pt]
  {\normalsize
    \textsuperscript{1}The Hong Kong University of Science and Technology (Guangzhou)\qquad
    \textsuperscript{2}The Chinese University of Hong Kong}%
}
\hypersetup{
  pdftitle={\thetitle},
  pdfauthor={\AuthorNames},
  pdfkeywords={Vision-Language-Action, Robot Manipulation, Action Representation, Latent World Models, Reinforcement Learning}
}

\makeatletter
\patchcmd{\@maketitle}{\vspace*{24pt}}{\vspace*{10pt}}{}{}
\patchcmd{\@maketitle}{\vskip .375in}{\vskip .20in}{}{}
\makeatother

\begin{document}
\raggedbottom
\maketitle
\begin{abstract}
Vision--Language--Action (VLA) models have shown strong potential in robotic manipulation, but imitation-based training primarily encourages them to reproduce demonstrated actions. Such supervision does not explicitly require a model to capture the underlying action dynamics and interaction semantics. A policy may therefore lack intrinsic physical action understanding, generating motions that resemble demonstrations without assessing whether their consequences advance the task. In this regard, we propose \textbf{RoboAct-WorldVLA}, a framework that reinforces action generation with a latent action-understanding world model. Given candidate actions from a flow-based generator or a pretrained VLA policy, the world model predicts their future action representations in a pretrained disentangled latent space. A language-aligned action-value evaluator uses prior action representations to assess whether the predicted future changes align with the task goal, suppressing uncertain or task-inconsistent actions. The prior action representations are generated by an existing action representation encoder, RoboAct-CLIP, which disentangles action dynamics from subject/object features to encourage more generalizable action representations. 
RoboAct-WorldVLA is trained offline using demonstrations, failed trajectories, and counterfactual candidates, then further refined online in simulation with environment rewards that improve the action generator and calibrate the evaluator. Experiments on RLBench, ManiSkill3, and real-world manipulation show consistent improvements, with average success-rate gains of 3.6--9.0 percentage points for the evaluated VLA backbones. Ablation studies and future-feature prediction diagnostics further support the utility of the action-understanding representations and the resulting prediction-and-evaluation framework. 

\end{abstract}

\section{Introduction}

Vision--Language--Action (VLA) models have shown strong potential in language-conditioned robotic manipulation by grounding visual observations and task instructions into executable robot actions \cite{xiaomi2026robotics0,pi05_2025,openvlaoft2025}. However, imitation-driven policies may lack intrinsic physical action understanding of the dynamics and interaction semantics underlying demonstrated motions. Such policies may reproduce familiar motion patterns without assessing whether their consequences are appropriate for the current interaction state and task goal. Learning transferable action representations and using them to guide physical action generation therefore remains an important problem. 

More specifically, current VLA policies are still trained primarily through imitation learning \cite{xiaomi2026robotics0,pi05_2025,openvlaoft2025,flower2025}. Like other high-capacity robotic action generators \cite{dexvla2025,hybridflow2026}, these policies are optimized to reproduce demonstrated actions, but their training objectives do not explicitly require them to assess what changes those actions would cause or whether these changes would help fulfill the language instruction. Consequently, a policy may generate an action that resembles a demonstration yet fails to advance the current task. Such action understanding is particularly relevant to multi-stage manipulation, where the robot needs to track the current action and interaction state and assess whether the consequences of a proposed action support subsequent task stages \cite{reflectiveplanning2025,robohorizon2025}.

A key challenge in enabling such action understanding is learning action representations that preserve the semantics of the same action across different subjects and scenes. Such representations should capture manipulation dynamics while reducing entanglement with the executor, object appearance, and environmental context. We therefore adopt RoboAct-CLIP \cite{roboactclip} as the action representation encoder. Pretrained on human and robot manipulation videos curated from RH20T~\cite{fang2023rh20t} and BridgeData V2~\cite{walke2023bridgedata}, RoboAct-CLIP models temporal feature changes, disentangles subject, action, and object information, and aligns their recombined semantic representations with language. Its temporal modeling and heterogeneous pretraining encourage shared action semantics across different executors and manipulated objects. These representations provide an action-understanding prior for downstream manipulation, combining temporal action dynamics with structured subject--action--object semantics. Building on these pretrained representations, we keep the encoder frozen and learn to predict the changes induced by candidate actions in its representation space, enabling subsequent evaluation of progress toward the task goal.

Leveraging action understanding during action generation is another challenge. Existing methods use world models to generate imagined rollouts for policy evaluation and refinement \cite{playworld2026,ctrlworld2025,world4rl2025}, infer actions from predicted visual futures \cite{mola2026}, or support policy learning and planning through latent or geometric prediction \cite{flare2025,pointworld2026}. However, image-generative approaches can incur substantial computational overhead and devote model capacity to appearance details unnecessary for control \cite{flare2025}. Furthermore, when future predictions are used only for action generation or auxiliary training, the model does not explicitly assess whether executing the proposed action would move the system toward the language-specified goal \cite{mola2026,flare2025}. We therefore predict candidate-conditioned changes in pretrained, disentangled action representations and learn an evaluator to assess whether these changes advance the task, guiding action selection and policy improvement without reconstructing future images.

To address these challenges, we propose \textbf{RoboAct-WorldVLA}, a framework that reinforces VLA action generation with a latent action-understanding world model. RoboAct-WorldVLA consists of an action generator, a latent world model, and an action-value alignment evaluator. The action generator proposes candidate actions; the world model predicts the future action representation after executing each candidate; and the evaluator judges whether the predicted future representation better follows the task direction, i.e. aligning the action value based on action understanding. Candidate actions with higher action-value alignment are selected or reinforced, while uncertain or off-trajectory actions are suppressed.

This formulation also reshapes the role of reinforcement learning. Instead of applying RL as isolated online trial-and-error after imitation learning, RoboAct-WorldVLA places reward-guided improvement inside the latent world-model and evaluator framework \cite{starevla2025,world4rl2025,pairvla2026}. The pretrained RoboAct-CLIP encoder \cite{roboactclip} remains frozen during offline training. The action generator is trained from demonstrations, the world model from successful and failed transitions, and the evaluator from successful, failed, and counterfactual candidates. Online, environment rewards refine the generator and calibrate the evaluator, while imitation, latent dynamics, semantic alignment, uncertainty, and action-regularization losses are retained to preserve stable action understanding \cite{starevla2025,world4rl2025,pairvla2026,univla2025}.

We evaluate RoboAct-WorldVLA on RLBench, ManiSkill3, and real-world manipulation \cite{robohorizon2025,pairvla2026}. RLBench is used to study offline pretraining followed by online reinforcement learning of a flow-based action generator \cite{robohorizon2025,flower2025}. ManiSkill3 is used to test whether the same framework can improve multiple open-source VLA policies when they serve as action generators \cite{pairvla2026,openvlaoft2025}. JAKA and NexArm experiments further assess the applicability of the framework to different robotic embodiments and real-world manipulation settings.
 Our contributions are summarized as follows:
\begin{itemize}
    \item \textbf{The RoboAct-WorldVLA framework.}
    We propose RoboAct-WorldVLA, a framework that uses action understanding to predict candidate action consequences and evaluate whether the predicted changes advance the language-specified task. The resulting action values guide both candidate selection and policy improvement.

    \item \textbf{A latent action-understanding world model.}
    We develop a world model that predicts candidate action consequences directly in a pretrained, disentangled latent space. By predicting future action representations and visual features, it avoids pixel-level reconstruction and provides compact, task-relevant predictions for action evaluation.

    \item \textbf{Action-Value-Guided Reinforcement Learning.}
    We develop a reinforcement learning scheme that updates the action-value evaluator with environment rewards and optimizes the action generator using the resulting value estimates. By evaluating predicted consequences against the language-specified goal, it reinforces actions that contribute to task completion.

    \item \textbf{Evaluation across simulation and real-world manipulation.}
    Experiments on RLBench, ManiSkill3, and selected real-world tasks show that RoboAct-WorldVLA improves both flow-based action generation and multiple open-source VLA backbones, with consistent gains supported by world-model and evaluator diagnostics.
\end{itemize}

\section{Related Work}

\paragraph{Vision--Language--Action Models.}
Recent VLA methods improve robotic manipulation through broader training data, spatial modeling, and efficient execution. $\pi_{0.5}$ combines heterogeneous training data with hierarchical subtask prediction \cite{pi05_2025}, while SpatialVLA introduces explicit spatial representations for observation encoding and action prediction \cite{spatialvla2025}. OpenVLA-OFT improves action decoding and fine-tuning efficiency \cite{openvlaoft2025}, and Xiaomi-Robotics-0 supports continuous execution through asynchronous action generation \cite{xiaomi2026robotics0}. While these advances strengthen action generation, their reported execution procedures do not explicitly compare alternative actions according to their predicted task progress. RoboAct-WorldVLA complements these policies by predicting and evaluating the consequences of executable action candidates before selection.

\paragraph{World Models for Action Generation and Planning.}
World models support manipulation through future-conditioned action generation and explicit planning. MoLA infers latent actions from imagined visual transitions \cite{mola2026}, requiring visual generation before action decoding. FLARE and LaWAM instead use latent future representations to guide policy learning and action generation without reconstructing future images \cite{flare2025,lawam2026}. However, conditioning action generation on a predicted future does not itself compare which executable candidate would better advance the task. Explicit planners address this distinction: Cosmos Policy and $\tau_0$-WM evaluate candidate consequences using predicted values or task progress \cite{cosmospolicy2026,tau0wm2026}. Such planning can introduce substantial inference costs, as reported by Cosmos Policy. GWM-MPC performs latent planning using language--future embedding similarity, with frozen semantic alignment serving as its selection criterion \cite{gwm2026}. RoboAct-WorldVLA predicts candidate-conditioned changes in representations of action dynamics and subject--action--object semantics, together with complementary visual features \cite{roboactclip}. An evaluator trained on action outcomes assesses these changes, while language-aligned progress and prediction uncertainty contribute to the final action value. This value guides both candidate selection and policy improvement, connecting explicit consequence prediction to reward-guided action generation without pixel-level reconstruction of future images.

\paragraph{Reinforcement Learning for VLA Policy Improvement.}
Recent approaches improve VLA policies through online reinforcement learning \cite{guo2025improving,simplevlarl2025,pirl2025}, stage-aware feedback \cite{starevla2025}, and advantage-conditioned learning \cite{pistar06}. VLA-RFT further uses a learned world simulator for policy optimization \cite{vlarft2025}. These methods primarily incorporate outcome information into policy training, while their reported deployment procedures generate actions from the optimized policy without explicitly predicting and ranking the consequences of multiple executable candidates. RoboAct-WorldVLA uses consequence evaluation during both training and deployment. During training, a learned evaluator assesses candidate-conditioned latent future predictions and guides the generator toward actions with better estimated outcomes. During deployment, the world model and evaluator remain active to compare newly proposed candidates and select actions according to their predicted progress toward the language-specified goal.

\section{Method}
\label{sec:method}

RoboAct-WorldVLA combines an action generator, a latent world model, and a language-aligned action-value evaluator. It predicts the consequences of candidate actions before execution and uses their estimated values for both action selection and policy improvement. Figure~\ref{fig:roboact_worldvla_framework} summarizes the framework. \textbf{All appendices are provided in the supplementary material; Appendix~\ref{app:architecture_details} details architectures and training objectives.}

\begin{figure*}[ht]
    \centering
    \includegraphics[width=\textwidth]{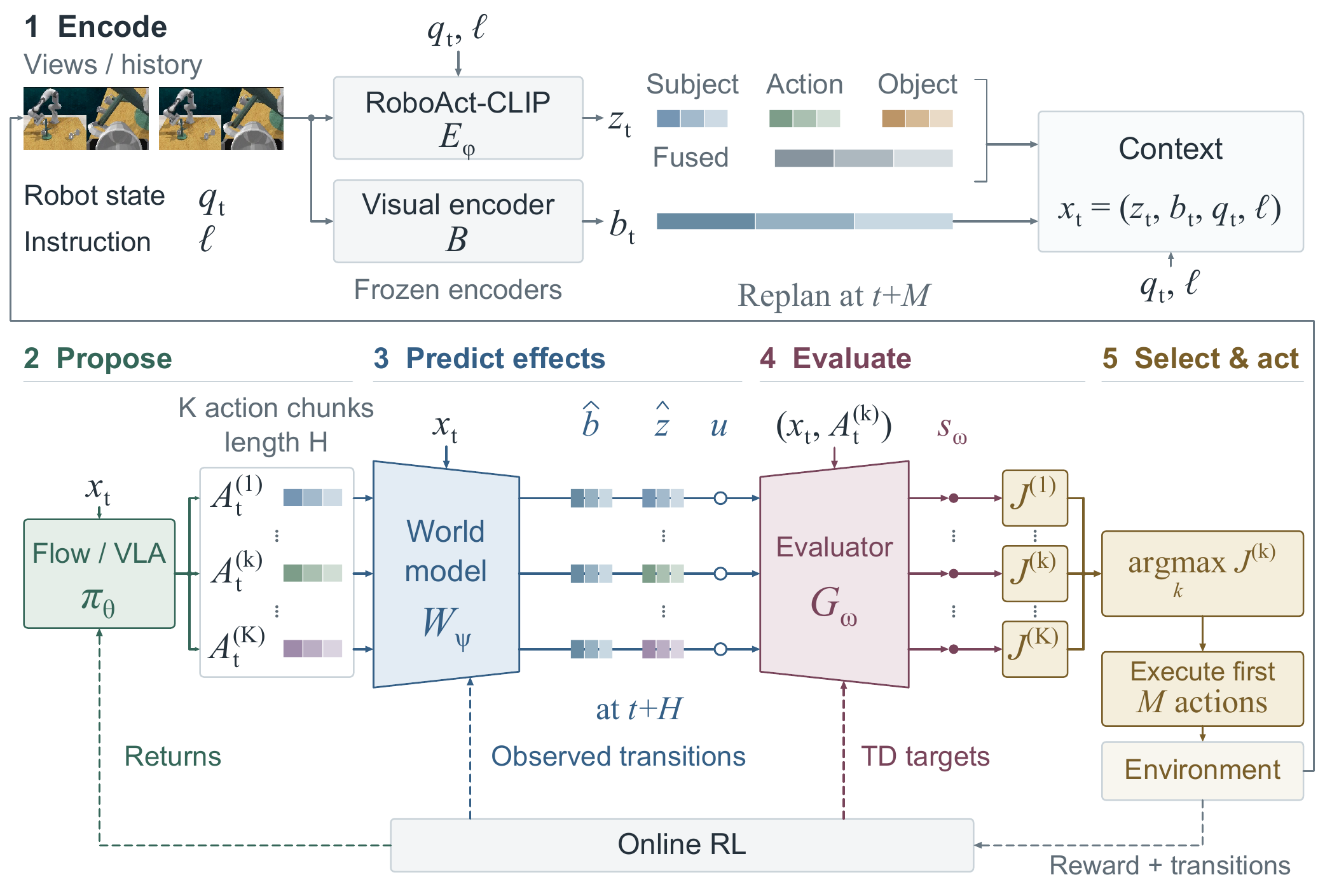}
    \caption{\textbf{Overview of RoboAct-WorldVLA.} Frozen encoders form the context. A flow policy or VLA proposes $K$ action chunks of length $H$. The world model predicts terminal features and uncertainty; the evaluator ranks candidates. Only the first $M\le H$ actions of the selected chunk are executed before replanning. Solid arrows denote inference; dashed arrows denote learning signals and parameter updates based on environment interaction during online fine-tuning. \textbf{The complete training procedure is summarized in Algorithm~\ref{alg:training} in Appendix~\ref{app:policy_details}.}}
    \label{fig:roboact_worldvla_framework}
    
\end{figure*}

\subsection{Problem Formulation and Overview}

At time $t$, the robot receives external-view and wrist-view observations, its proprioceptive state $q_t$, and a language instruction $\ell$. A frozen RoboAct-CLIP encoder~\cite{roboactclip} extracts representations from the observation history: $z_t=\{z_t^{\mathrm{sub}},z_t^{\mathrm{act}},z_t^{\mathrm{obj}},z_t^{\mathrm{fuse}}\}$. The first three representations describe the executor, action, and object; the fused representation combines visual and language information. Their disentanglement and action--text alignment are inherited from RoboAct-CLIP pretraining. A separate frozen visual encoder extracts $b_t$ from the two camera views. These features provide the representation space for learning candidate-conditioned consequence prediction and evaluation.

At each decision step, the generator proposes candidate action chunks, the world model predicts their consequences, and the evaluator ranks them against the language-specified goal. The robot executes the selected action prefix and replans after receiving new observations.

\subsection{Action Generator}

The generator proposes a fixed budget of $K$ candidate action chunks, $A_t^{(k)}=(a_t^{(k)},\ldots,a_{t+H-1}^{(k)})\in\mathbb{R}^{H\times d_a}$. Every candidate is evaluated under the same budget.

We instantiate the generator as either a flow-based policy or an open-source VLA policy. The flow-based policy is trained from demonstrations. For VLA adaptation, we update LoRA~\cite{hu2021lora} modules, lightweight adapters, and the action head while keeping the main backbone frozen. Each VLA uses its native observation and language inputs, while the world model and evaluator assess its action candidates in the shared latent representation space. \textbf{Generator training and adaptation objectives are detailed in Appendix~\ref{app:policy_details}.}

\subsection{Latent Action-Understanding World Model}

The world model learns what changes may result from executing a candidate action, providing predicted consequences for evaluating progress toward the task goal. For an action prefix $A_{t,h}^{(k)}=(a_t^{(k)},\ldots,a_{t+h-1}^{(k)})$, it predicts
\begin{equation}
\label{eq:wm_prefix}
    \begin{aligned}
    &(\hat{b}_{t+h}^{(k)},\hat{z}_{t+h}^{(k)},u_h^{(k)})\\
    &\qquad =W_{\psi}(z_t,b_t,q_t,A_{t,h}^{(k)},\ell,h),
    \end{aligned}
\end{equation}
where $\hat{b}_{t+h}^{(k)}$ and $\hat{z}_{t+h}^{(k)}$ are future visual and RoboAct-CLIP features, and $u_h^{(k)}$ represents prediction uncertainty. Each query predicts one endpoint. Planning uses $h=H$ to evaluate the complete candidate chunk. Optional online updates use the actually executed prefix, with $h=m\le M$ for a maximum execution-prefix length $M\le H$, and targets from the corresponding observed endpoint.

We train on successful and failed transitions, $\mathcal D_{\mathrm{wm}}=\mathcal D_{\mathrm{succ}}\cup\mathcal D_{\mathrm{fail}}$, with future targets from the frozen encoders:
\begin{equation}
\label{eq:wm_loss_main}
\begin{aligned}
\mathcal L_{\mathrm{wm}}=\mathbb E_{\mathcal D_{\mathrm{wm}}}\big[
 &\lambda_b\mathcal D(\hat b_{t+h},\mathrm{sg}(b_{t+h}))\\
+&\lambda_z\mathcal D(\hat z_{t+h},\mathrm{sg}(z_{t+h}))\\
+&\lambda_\Delta\mathcal D(\hat z_{t+h}-z_t,\mathrm{sg}(z_{t+h}-z_t))\\
+&\lambda_u\mathcal L_{\mathrm{unc}}(\hat b_{t+h},b_{t+h},u_h)\big].
\end{aligned}
\end{equation}
Here $\mathcal D$ combines cosine distance and regression loss, $\mathrm{sg}$ denotes stop-gradient, and $\mathcal L_{\mathrm{unc}}$ supervises uncertainty. The evaluator uses current features, predicted features, and their differences to assess candidates against the language goal. This makes action consequences an explicitly supervised intermediate representation for evaluation, without pixel-level reconstruction of future images. \textbf{Architecture and uncertainty details are in Appendix~\ref{app:wm_details}.}

\subsection{Action-Value-Guided Reinforcement Learning}

For each candidate, the trainable evaluator $G_\omega$ uses the current and predicted features, candidate action, robot state, language instruction, prediction horizon, and uncertainty to produce a base score $s_\omega^{(k)}$. The final action value is
\begin{equation}
\label{eq:final_action_value}
\begin{aligned}
J^{(k)}={}&s_\omega^{(k)}+\lambda_{\mathrm{sem}}\widetilde{\Delta}_{\mathrm{sem}}^{(k)}
    +\lambda_{\mathrm{feas}}s_{\mathrm{feas}}^{(k)}\\
    &-\lambda_u u^{(k)}-\lambda_c C(A_t^{(k)}),
\end{aligned}
\end{equation}
where $u^{(k)}=u_H^{(k)}$ during planning. Using RoboAct-CLIP's frozen visual/action and language projections $\Phi_v$ and $\Phi_l$, we define
\begin{equation}
\label{eq:semantic_progress_main}
\begin{aligned}
c_t&=\cos(\Phi_v(b_t,z_t),\Phi_l(\ell)),\\
\hat c_{t+H}^{(k)}&=\cos\!\big(\Phi_v(\hat b_{t+H}^{(k)},\hat z_{t+H}^{(k)}),\Phi_l(\ell)\big),\\
\widetilde\Delta_{\mathrm{sem}}^{(k)}&=\sigma\!\left(\frac{\tau_u-u^{(k)}}{T_u}\right)(\hat c_{t+H}^{(k)}-c_t).
\end{aligned}
\end{equation}
Here $\sigma$ is sigmoid, $\tau_u$ is the uncertainty threshold, and $T_u$ is the gate temperature. This term quantifies the predicted gain in action--language alignment. The terms $s_{\mathrm{feas}}$ and $C(A)$ account for feasibility and action magnitude or smoothness. We select $k^\star=\arg\max_k J^{(k)}$, execute at most $M\le H$ actions, and replan. \textbf{Evaluator details are in Appendix~\ref{app:evaluator_details}.}

Offline training uses successful, failed, and counterfactual candidates. The evaluator's offline objective includes the pairwise ranking term
\begin{equation}
\label{eq:offline_ranking_main}
\mathcal L_{\mathrm{rank}}=\max\!\left(0,\delta_{\mathrm{rank}}-J^++J^-\right),
\end{equation}
where $J^+$ and $J^-$ are the action values of preferred and non-preferred candidates, and $\delta_{\mathrm{rank}}$ is the ranking margin. The complete offline objective is given in Appendix~\ref{app:evaluator_details}.

After executing $m\le M$ actions, online training uses
\begin{equation}
\label{eq:reward_main}
r_t=r_t^{\mathrm{env}}+\eta_{\mathrm{sem}}(c_{t+m}-c_t)-\eta_c C(A_t^{\mathrm{sel}}),
\end{equation}
where $c_{t+m}$ uses the observed future features. Setting $\eta_{\mathrm{sem}}=0$ disables semantic reward shaping. For a nonterminal transition, the evaluator uses the temporal-difference target
\begin{equation}
\label{eq:evaluator_td}
    \begin{aligned}
    y_t&=r_t+\gamma\max_j J_{t+m}^{(j)},\\
    \mathcal L_{\mathrm{eval}}^{\mathrm{RL}}&=
    \left(J_t^{\mathrm{sel}}-\mathrm{sg}(y_t)\right)^2,
    \end{aligned}
\end{equation}
where $J_t^{\mathrm{sel}}$ is the selected candidate's value and $\mathrm{sg}$ denotes stop-gradient.

For the flow generator, value-based advantages weight the flow-matching loss:
\begin{equation}
\label{eq:generator_update_main}
\begin{aligned}
\mathcal L_{\mathrm{gen}}^{\mathrm{RL}}&=w_t\mathcal L_{\mathrm{FM}}(A_t^{\mathrm{sel}}),\\
w_t&=\mathrm{sg}\!\left[\exp\!\left(\widehat{\mathrm{Adv}}_t/\alpha\right)\right],
\end{aligned}
\end{equation}
where $\widehat{\mathrm{Adv}}_t$ is an advantage estimate and $\alpha$ is the weighting temperature. VLA policies update LoRA modules, adapters, and the action head through policy gradients when action log-probabilities are available, or advantage-weighted action regression otherwise. The world model and evaluator remain active at deployment. \textbf{Full objectives are in Appendix~\ref{app:policy_details}.}

\section{Experiments and Mechanism Analysis}
\label{sec:experiments}

We evaluate \textbf{RoboAct-WorldVLA} on RLBench using the full offline-to-online pipeline with a flow-based action generator, on ManiSkill3 to assess whether the framework improves the performance of open-source VLA policies, and on JAKA and NexArm for real-world manipulation with multi-view observations. RLBench and ManiSkill3 use offline training followed by online refinement, whereas the JAKA and NexArm experiments use offline training only. The world model and evaluator are used for candidate selection in all settings.

For comparisons between separately trained configurations, we match the amount of training data and the number of training steps, except where explicitly altered by the ablation.

\textbf{RLBench}~\cite{james2020rlbench}. We evaluate RoboAct-WorldVLA on ten RLBench tasks using a flow-based action generator. The task suite covers precision insertion, multi-object arrangement, articulated-object interaction, sorting, stacking, and long-horizon placement. We evaluate our method using four random seeds, with 100 evaluation episodes per task for each seed, and report the mean and sample standard deviation of success rates across seeds (Table~\ref{tab:rlbench_results}).

\begin{table*}[t]
\centering
\caption{RLBench success rates (\%). Avg. covers the ten listed tasks.}
\label{tab:rlbench_results}
\scriptsize
\setlength{\tabcolsep}{0.7pt}
\newcommand{\rlsr}[2]{\ensuremath{#1_{\pm#2}}}
\resizebox{\linewidth}{!}{%
\begin{tabular}{@{}lc*{10}{c}@{}}
\toprule
\textbf{Model}
& \makecell{\textbf{Avg.}}
& \makecell{Insert\\Peg}
& \makecell{Place\\Cups}
& \makecell{Place\\Wine}
& \makecell{Put in\\Cup.}
& \makecell{Screw\\Bulb}
& \makecell{Sort\\Shape}
& \makecell{Stack\\Blocks}
& \makecell{Stack\\Cups}
& \makecell{Sweep\\Dustpan}
& \makecell{Turn\\Tap} \\
\midrule
\makecell[l]{PerAct\\\cite{shridhar2023perceiver}} & 28.4 & \rlsr{5.6}{4.1} & \rlsr{2.4}{3.2} & \rlsr{44.8}{7.8} & \rlsr{28.0}{4.4} & \rlsr{17.6}{2.0} & \rlsr{16.8}{4.7} & \rlsr{26.4}{3.2} & \rlsr{2.4}{2.0} & \rlsr{52.0}{0.0} & \rlsr{88.0}{4.4} \\
\makecell[l]{RVT\\\cite{goyal2023rvt}} & 46.1 & \rlsr{11.2}{3.0} & \rlsr{4.0}{2.5} & \rlsr{91.0}{5.2} & \rlsr{49.6}{3.2} & \rlsr{48.0}{5.7} & \rlsr{36.0}{2.5} & \rlsr{28.8}{3.9} & \rlsr{26.4}{8.2} & \rlsr{72.0}{0.0} & \rlsr{93.6}{4.1} \\
\makecell[l]{RVT-2\\\cite{goyal2024rvt}} & 71.0 & \rlsr{40.0}{0.0} & \rlsr{38.0}{4.5} & \rlsr{95.0}{3.3} & \rlsr{66.0}{4.5} & \rlsr{88.0}{4.9} & \rlsr{35.0}{7.1} & \rlsr{\mathbf{80.0}}{2.8} & \rlsr{69.0}{5.9} & \rlsr{\mathbf{100.0}}{0.0} & \rlsr{\mathbf{99.0}}{1.7} \\
\makecell[l]{SAM2ACT\\\cite{fang2025sam2act}} & 80.1 & \rlsr{84.0}{5.7} & \rlsr{47.0}{6.0} & \rlsr{93.0}{3.8} & \rlsr{75.0}{3.8} & \rlsr{89.0}{2.0} & \rlsr{64.0}{4.6} & \rlsr{76.0}{8.6} & \rlsr{78.0}{4.0} & \rlsr{99.0}{2.0} & \rlsr{96.0}{5.7} \\
\makecell[l]{BridgeVLA\\\cite{li2026bridgevla}} & 79.4 & \rlsr{88.0}{2.8} & \rlsr{58.4}{10.0} & \rlsr{88.0}{2.8} & \rlsr{73.6}{4.6} & \rlsr{87.2}{6.6} & \rlsr{60.8}{7.7} & \rlsr{76.8}{8.7} & \rlsr{81.6}{3.6} & \rlsr{87.2}{1.8} & \rlsr{92.8}{3.3} \\
\makecell[l]{TGM-VLA\\\cite{tgmvla2026}} & 83.8 & \rlsr{94.0}{2.3} & \rlsr{60.0}{7.3} & \rlsr{94.0}{2.3} & \rlsr{83.0}{2.0} & \rlsr{89.0}{3.8} & \rlsr{80.0}{5.7} & \rlsr{70.0}{4.0} & \rlsr{87.0}{2.0} & \rlsr{88.0}{4.6} & \rlsr{93.0}{3.8} \\
\midrule
\textbf{RoboAct-WorldVLA} & \textbf{86.0} & \rlsr{\mathbf{95.0}}{1.2} & \rlsr{\mathbf{64.0}}{2.9} & \rlsr{\mathbf{95.3}}{2.6} & \rlsr{\mathbf{85.3}}{5.3} & \rlsr{\mathbf{90.3}}{3.1} & \rlsr{\mathbf{83.0}}{1.4} & \rlsr{73.3}{3.1} & \rlsr{\mathbf{89.0}}{4.1} & \rlsr{90.3}{2.8} & \rlsr{94.3}{1.9} \\
\bottomrule
\end{tabular}%
}

\end{table*}

\textbf{ManiSkill3}~\cite{tao2025maniskill3}. We evaluate whether RoboAct-WorldVLA can be used with different open-source VLA generators. Each VLA backbone serves as the action generator, while the latent world model and action-value evaluator are used as the shared consequence-aware decision layer. The baseline VLA policies are fine-tuned for the target tasks. Their RoboAct-WorldVLA counterparts follow the framework's training procedure, including online refinement on ManiSkill3, and use candidate selection at inference. Table~\ref{tab:maniskill3_results} compares the success rates of these trained configurations. \textbf{See Appendix~\ref{app:maniskill3_qualitative} for qualitative rollout visualizations.}

\begin{table*}[t]
\centering
\caption{\textbf{ManiSkill results.} Success rates (\%) of fine-tuned VLA baselines and their RoboAct-WorldVLA variants.}
\label{tab:maniskill3_results}
\scriptsize
\setlength{\tabcolsep}{2.0pt} 
\resizebox{\textwidth}{!}{
\begin{tabular}{@{}lccccc|cc@{}}
\toprule
\textbf{Method} 
& \makecell{Pick Cube}
& \makecell{Stack Cube}
& \makecell{Pick Single YCB}
& \makecell{Pick Single EGAD}
& \makecell{Pick Clutter YCB}
& Avg.
& $\Delta$ Avg. \\
\midrule
OpenVLA~\cite{kim2024openvla}        & 65 & 55 & 0 & 15 & 0 & 27.0 & -- \\
OpenVLA + RoboAct-WorldVLA           & 68 & 59 & 8 & 23 & 6 & 32.8 & +5.8 \\
Dita~\cite{hou2025dita}               & 79 & 80 & 62 & 72 & 36 & 65.8 & -- \\
Dita + RoboAct-WorldVLA               & 82 & 83 & 66 & 76 & 42 & 69.8 & +4.0 \\
CogACT~\cite{li2024cogact}           & 95 & 90 & 65 & 75 & 25 & 70.0 & -- \\
CogACT + RoboAct-WorldVLA            & 96 & 92 & 69 & 79 & 32 & 73.6 & +3.6 \\
\bottomrule
\end{tabular}
}
\end{table*}

\begin{figure*}[t]
\centering
\includegraphics[width=0.85\textwidth]{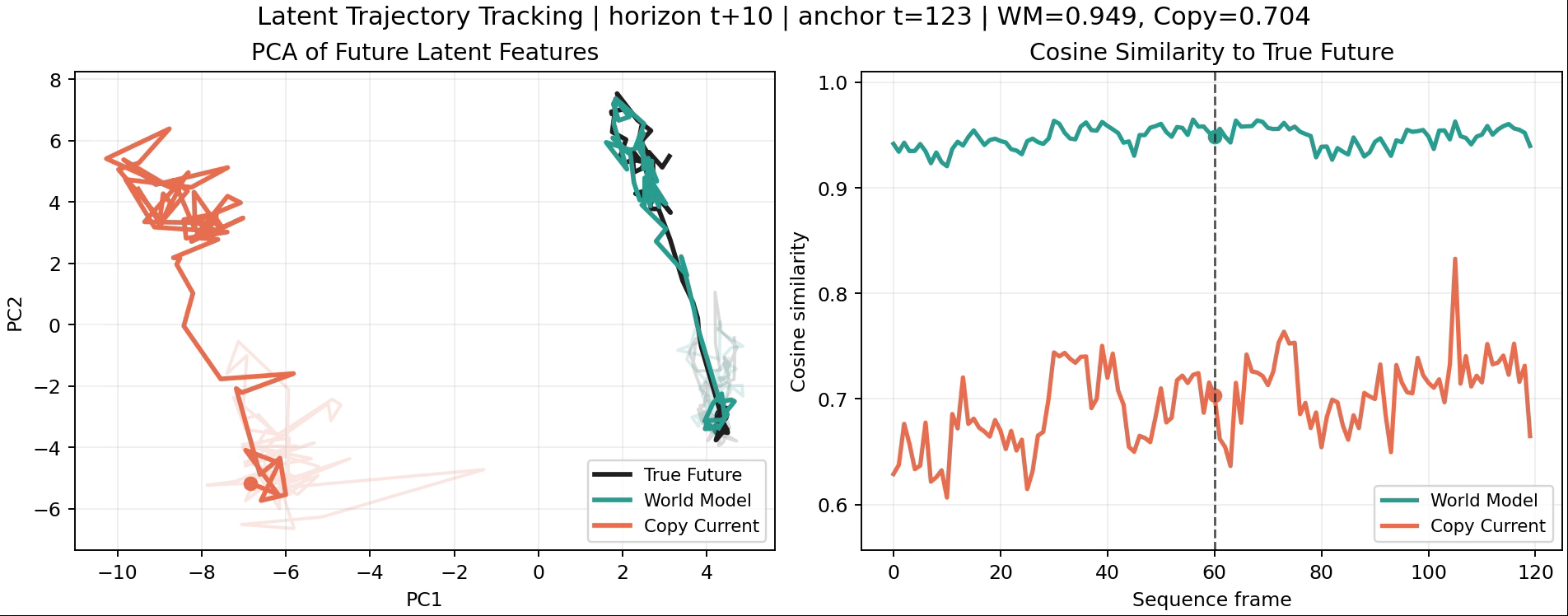}
\caption{\textbf{Future-feature prediction at $h=10$.} Left: PCA trajectories of true future features, world-model predictions, and copy-current. Right: cosine similarity to the true future features along the visualization sequence.}
\label{fig:wm_latent_tracking_main}
\end{figure*}

\begin{figure*}[t]
\centering
\begin{minipage}[t]{0.48\textwidth}
\centering
{\small\textbf{Selected} ($J_{\log}=0.8001$)}\par\smallskip
\begin{minipage}[t]{0.32\linewidth}
\centering
{\small $t=179$}\par\smallskip
\includegraphics[width=\linewidth]{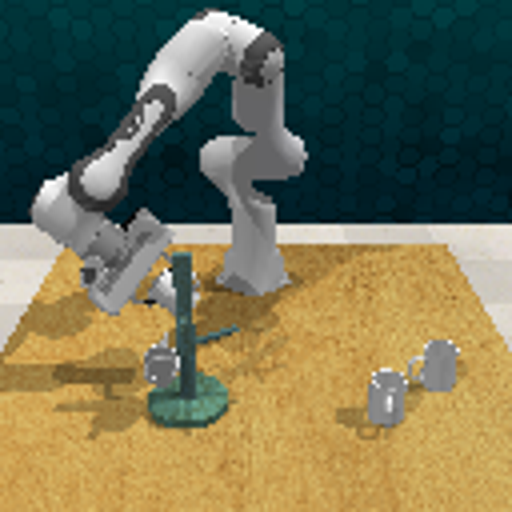}
\end{minipage}\hfill
\begin{minipage}[t]{0.32\linewidth}
\centering
{\small $t+20=199$}\par\smallskip
\includegraphics[width=\linewidth]{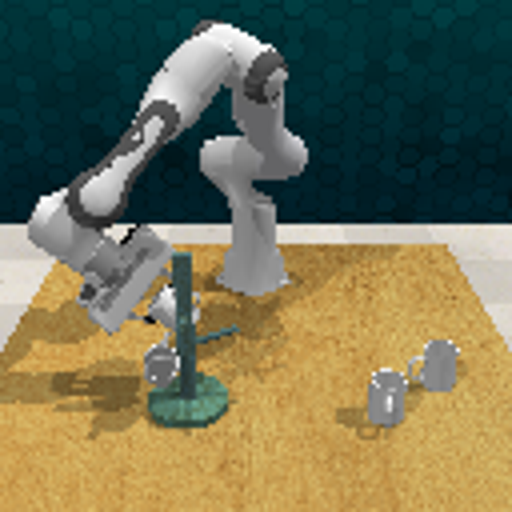}
\end{minipage}\hfill
\begin{minipage}[t]{0.32\linewidth}
\centering
{\small Final: 208}\par\smallskip
\includegraphics[width=\linewidth]{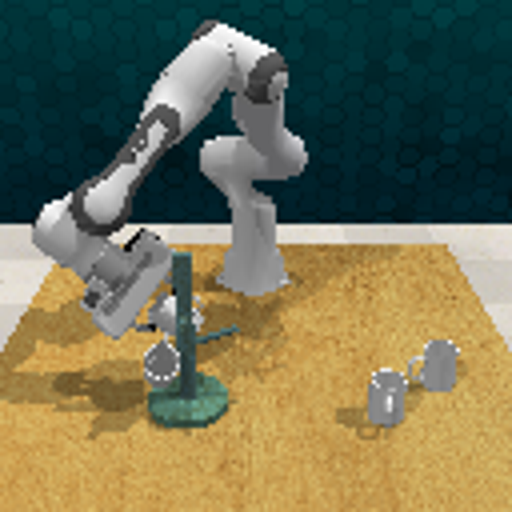}
\end{minipage}
\end{minipage}\hfill
\begin{minipage}[t]{0.48\textwidth}
\centering
{\small\textbf{Rejected} ($J_{\log}=0.7946$)}\par\smallskip
\begin{minipage}[t]{0.32\linewidth}
\centering
{\small $t=179$}\par\smallskip
\includegraphics[width=\linewidth]{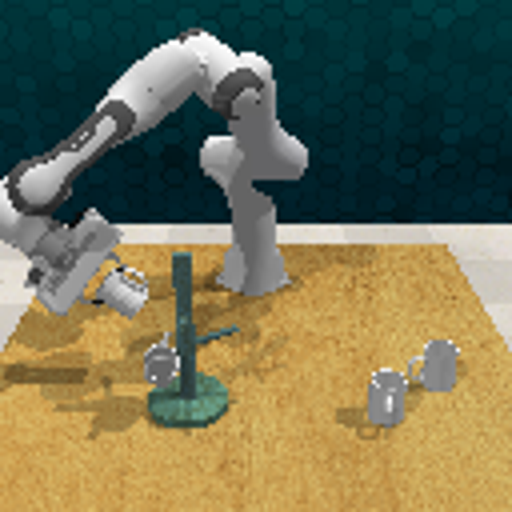}
\end{minipage}\hfill
\begin{minipage}[t]{0.32\linewidth}
\centering
{\small $t+20=199$}\par\smallskip
\includegraphics[width=\linewidth]{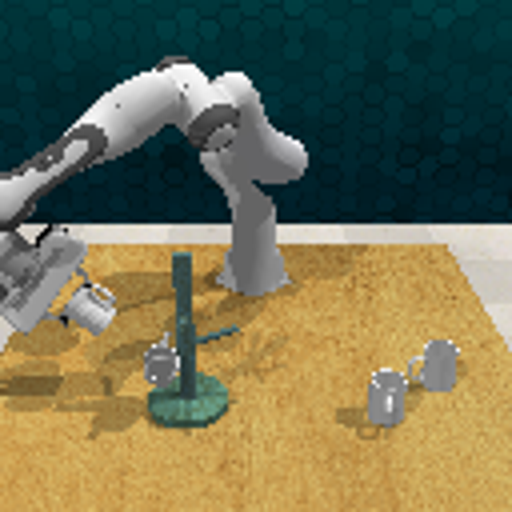}
\end{minipage}\hfill
\begin{minipage}[t]{0.32\linewidth}
\centering
{\small Final: 280}\par\smallskip
\includegraphics[width=\linewidth]{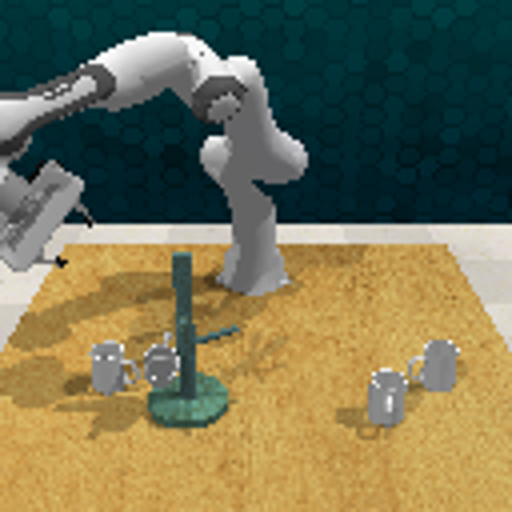}
\end{minipage}
\end{minipage}
\caption{\textbf{Candidate evaluation in RLBench Place Cups.} Left: selected candidate ($J_{\log}=0.8001$), followed by successful placement. Right: rejected candidate ($J_{\log}=0.7946$), followed by incorrect placement. Candidates are scored under the same observation; panels show frames from the corresponding rollouts at $t=179$, $t+20$, and their final steps.}
\label{fig:place_cups_selection_main}
\end{figure*}

\textbf{Real-world experiments.} We evaluate RoboAct-WorldVLA on three EFM-10~\cite{he2026towards} tasks using the dual-arm JAKA platform: \textit{Toy-Match} for semantic grounding, \textit{Cup-Hang} for bimanual manipulation under occlusion, and \textit{Box-Push} for contact-rich action-effect prediction (Table~\ref{tab:real_world_results}a). On NexArm, we evaluate placing specified fruit or vegetables into a basket, stacking blocks, pushing a block into a target region, and hanging a cup (Table~\ref{tab:real_world_results}b). Training data for NexArm were collected through teleoperation. \textbf{Appendix~\ref{app:real_world_setup} details both platforms; Appendices~\ref{app:real_world_qualitative} and~\ref{app:nexarm_demonstrations} show qualitative task sequences on JAKA and NexArm, respectively.}

\begin{table*}[t]
\centering
\caption{\textbf{Real-world results.} Success rates (\%) on JAKA and NexArm. $\Delta$ is the mean task-wise gain.}
\label{tab:real_world_results}
\scriptsize
\setlength{\tabcolsep}{3pt}
\begin{tabular*}{\textwidth}{@{\extracolsep{\fill}}lccc|cc@{}}
\toprule
\multicolumn{6}{l}{\textbf{(a) JAKA}} \\
\midrule
\textbf{Method}
& Toy-Match & Cup-Hang & Box-Push
& Avg. SR & $\Delta$ Avg. \\
\midrule
OpenVLA~\cite{kim2024openvla} & 48.0 & 57.0 & 20.0 & 41.7 & -- \\
OpenVLA + RoboAct-WorldVLA & 57.0 & 67.0 & 28.0 & 50.7 & +9.0 \\
Dita~\cite{hou2025dita} & 62.0 & 70.0 & 32.0 & 54.7 & -- \\
Dita + RoboAct-WorldVLA & 68.0 & 78.0 & 38.0 & 61.3 & +6.7 \\
CogACT~\cite{li2024cogact} & 67.0 & 77.0 & 35.0 & 59.7 & -- \\
CogACT + RoboAct-WorldVLA & 73.0 & 85.0 & 43.0 & 67.0 & +7.3 \\
\bottomrule
\end{tabular*}
\par\vspace{4pt}
\begin{tabular*}{\textwidth}{@{\extracolsep{\fill}}lcccc|cc@{}}
\toprule
\multicolumn{7}{l}{\textbf{(b) NexArm}} \\
\midrule
\textbf{Method} & \makecell{Pick-and-\\place} & \makecell{Stack\\Blocks} & \makecell{Push\\Block} & \makecell{Cup\\Hang} & Avg. SR & $\Delta$ Avg. \\
\midrule
OpenVLA & 64.0 & 42.0 & 75.0 & 42.0 & 55.8 & -- \\
OpenVLA + RoboAct-WorldVLA & 66.0 & 56.0 & 78.0 & 47.0 & 61.8 & +6.0 \\
Dita & 71.0 & 57.0 & 85.0 & 50.0 & 65.8 & -- \\
Dita + RoboAct-WorldVLA & 73.0 & 64.0 & 87.0 & 60.0 & 71.0 & +5.3 \\
CogACT & 75.0 & 63.0 & 90.0 & 57.0 & 71.3 & -- \\
CogACT + RoboAct-WorldVLA & 78.0 & 67.0 & 92.0 & 65.0 & 75.5 & +4.3 \\
\bottomrule
\end{tabular*}
\end{table*}

\textbf{Real-world future-feature prediction.}
The supplementary video also examines world-model predictions during real robot manipulation. In the illustrated JAKA Cup-Hang sample, the cosine similarity between predicted and observed future features at $h=10$ is \textbf{0.846}, compared with \textbf{0.742} for copy-current, indicating that the world model better captures the subsequent feature change in this example. \textbf{See the supplementary video for multi-view observations, comparisons across prediction horizons, and additional real-world examples.}

\begin{table*}[!t]
\centering
\caption{\textbf{Ablation study.} Four-task RLBench success rates (\%); $\pm$ gives the average sample SD of two four-seed groups (100 episodes/task/seed). Latency is relative to RoboAct-WorldVLA ($K=6$; 100\%).}
\label{tab:ablation}
\scriptsize
\newcommand{\ablsr}[2]{\ensuremath{#1_{\pm#2}}}
\setlength{\tabcolsep}{2.2pt}
\begin{tabular*}{\linewidth}{@{\extracolsep{\fill}}lrrrrrrr@{}}
\toprule
\textbf{Variant} & \makecell{Place\\Cups} & \makecell{Stack\\Blocks} & \makecell{Sort\\Shape} & \makecell{Put in\\Cup.} & \textbf{Avg.} & $K$ & \makecell{Rel.\\latency} \\
\midrule
\multicolumn{8}{@{}l}{\textit{A. Candidate selection}} \\
Direct execution (Encoder + policy) & \ablsr{56.3}{3.6} & \ablsr{64.8}{3.6} & \ablsr{74.3}{4.5} & \ablsr{77.8}{2.3} & \ablsr{68.3}{1.9} & 1 & 50.7 \\
Random selection (6 candidates) & \ablsr{57.3}{3.8} & \ablsr{65.8}{5.7} & \ablsr{75.3}{4.6} & \ablsr{78.8}{5.3} & \ablsr{69.3}{2.2} & 6 & 98.0 \\
Evaluator-only (AC-style RL) & \ablsr{56.5}{4.7} & \ablsr{65.0}{3.7} & \ablsr{74.5}{3.6} & \ablsr{78.0}{2.8} & \ablsr{68.5}{1.8} & 6 & 75.0 \\
\midrule
\multicolumn{8}{@{}l}{\textit{B. System training, data, and components}} \\
Without online fine-tune & \ablsr{60.3}{6.7} & \ablsr{69.8}{2.8} & \ablsr{78.3}{2.4} & \ablsr{81.8}{1.6} & \ablsr{72.5}{2.4} & 6 & 98.9 \\
Success-only data & \ablsr{58.8}{5.0} & \ablsr{67.3}{2.3} & \ablsr{76.8}{3.6} & \ablsr{80.0}{4.4} & \ablsr{70.7}{2.1} & 6 & 100.6 \\
Fused-feature WM (w/o RoboAct-CLIP) & \ablsr{57.3}{4.2} & \ablsr{66.0}{4.1} & \ablsr{75.8}{5.5} & \ablsr{79.0}{7.0} & \ablsr{69.5}{2.3} & 6 & 96.6 \\
Non-aligned evaluator & \ablsr{58.0}{4.7} & \ablsr{66.8}{2.5} & \ablsr{76.3}{4.1} & \ablsr{79.8}{2.3} & \ablsr{70.2}{2.1} & 6 & 95.4 \\
Without uncertainty scoring & \ablsr{60.8}{2.5} & \ablsr{69.0}{6.5} & \ablsr{78.8}{7.5} & \ablsr{82.0}{3.0} & \ablsr{72.6}{2.0} & 6 & 93.1 \\
\midrule
\multicolumn{8}{@{}l}{\textit{C. Candidate budget}} \\
RoboAct-WorldVLA ($K=1$) & \ablsr{56.8}{3.9} & \ablsr{65.3}{5.9} & \ablsr{74.8}{4.0} & \ablsr{78.3}{5.3} & \ablsr{68.8}{2.9} & 1 & 60.0 \\
RoboAct-WorldVLA ($K=3$) & \ablsr{61.0}{5.3} & \ablsr{70.0}{1.6} & \ablsr{79.0}{3.1} & \ablsr{82.0}{2.4} & \ablsr{73.0}{2.3} & 3 & 70.1 \\
RoboAct-WorldVLA ($K=12$) & \ablsr{64.3}{2.8} & \ablsr{73.8}{5.7} & \ablsr{83.3}{6.5} & \ablsr{85.8}{2.4} & \ablsr{76.8}{3.0} & 12 & 151.7 \\
\midrule
\textbf{RoboAct-WorldVLA} & \ablsr{\mathbf{64.0}}{\mathbf{2.9}} & \ablsr{\mathbf{73.3}}{\mathbf{3.1}} & \ablsr{\mathbf{83.0}}{\mathbf{1.4}} & \ablsr{\mathbf{85.3}}{\mathbf{5.3}} & \ablsr{\mathbf{76.4}}{\mathbf{1.2}} & \textbf{6} & \textbf{100.0} \\
\bottomrule
\end{tabular*}
\end{table*}

\textbf{Ablation settings (Table~\ref{tab:ablation}).}
Direct execution, random selection, and the full RoboAct-WorldVLA system use the same generator checkpoint at evaluation. These comparisons assess inference-time candidate selection with the learned generator held fixed.
\emph{Direct execution (Encoder + policy)} removes the world model and evaluator and executes the action generated by the policy.
\emph{Random selection (6 candidates)} runs the full candidate generation, world-model prediction, and evaluation pipeline, but selects uniformly among six candidates without using their scores.
\emph{Evaluator-only (AC-style RL)} is an independently trained actor--critic variant without a world model. At each decision step, its policy samples six candidate action chunks, and the critic scores these candidates for selection. This matches the candidate budget of $K=6$ used by RoboAct-WorldVLA. The critic uses the current representations, robot state, language instruction, and candidate action, without predicted future features or prediction-derived semantic and uncertainty signals. Both the generator and critic are updated during reinforcement learning, yielding a generator checkpoint distinct from that shared by direct execution, random selection, and the full system.
\emph{Without online fine-tuning} retains offline training and candidate selection but omits the online reward-guided training stage. This comparison assesses online refinement of the framework as a whole, including policy improvement and evaluator calibration.
\emph{Success-only data} removes failed trajectories and counterfactual candidates from world-model and evaluator training.
\emph{Fused-feature world model (w/o RoboAct-CLIP)} replaces the RoboAct-CLIP representations with a single fused latent feature.
\emph{Non-aligned evaluator} replaces frozen action--text aligned projections with an MLP over unaligned visual/action features and language embeddings.
\emph{Without uncertainty scoring} excludes uncertainty from candidate evaluation.
The $K$-sweep changes only the number of evaluated candidates; the $K=1$ configuration still runs prediction and scoring. RoboAct-WorldVLA with $K=6$ is the common reference for all groups.

\subsection{Result Analysis}
\label{sec:result_analysis}

\textbf{Overall performance.}
On RLBench, RoboAct-WorldVLA reaches a ten-task average success rate of \textbf{86.0\%}, outperforming TGM-VLA by \textbf{2.2} percentage points and leading on seven of ten tasks. On ManiSkill3, adding WorldVLA improves OpenVLA, Dita, and CogACT by \textbf{5.8}, \textbf{4.0}, and \textbf{3.6} percentage points on average, respectively. On JAKA, the mean task-wise gains are \textbf{9.0}, \textbf{6.7}, and \textbf{7.3} percentage points for OpenVLA, Dita, and CogACT, respectively; the corresponding gains on NexArm are \textbf{6.0}, \textbf{5.3}, and \textbf{4.3} points.

\textbf{Inference-time candidate selection.}
With the same generator checkpoint, RoboAct-WorldVLA achieves an average success rate of \textbf{76.4\%}, compared with \textbf{68.3\%} for direct execution and \textbf{69.3\%} for random selection (Table~\ref{tab:ablation}). The \textbf{8.1}-percentage-point improvement over direct execution reflects the benefit of evaluating and selecting among multiple candidates. At the same candidate budget of $K=6$, the \textbf{7.1}-percentage-point improvement over random selection supports the use of action values to guide candidate selection.

\textbf{Comparison with actor--critic training.}
With matched training-data sizes and training steps, RoboAct-WorldVLA achieves an average success rate of \textbf{76.4\%}, compared with \textbf{68.5\%} for the independently trained actor--critic baseline. This \textbf{7.9}-percentage-point improvement demonstrates the advantage of using action understanding to predict candidate action consequences and using these predictions to guide action selection and policy improvement.

\textbf{Component ablations and candidate budget.}
The full framework achieves an average success rate of \textbf{76.4\%}, compared with \textbf{72.5\%} without online fine-tuning, a difference of \textbf{3.9} percentage points (Table~\ref{tab:ablation}). This comparison measures the benefit of the joint online refinement stage, which updates both the generator and the evaluator. The fused-feature world model and non-aligned evaluator achieve \textbf{69.5\%} and \textbf{70.2\%}, respectively, supporting the usefulness of the chosen representation and evaluator designs within this framework. Training only with successful data or removing uncertainty scoring also reduces performance. The candidate-budget sweep further shows a success--latency trade-off: $K=6$ reaches \textbf{76.4\%}, whereas $K=12$ gives only a marginal gain to \textbf{76.8\%} but increases relative latency from \textbf{100.0\%} to \textbf{151.7\%}. We therefore use $K=6$ as the default setting.

\textbf{See Appendix~\ref{app:limitations} for limitations.}

\subsection{World-Model Prediction and Action Evaluation}
\label{sec:mechanism_analysis}

\textbf{Future-feature prediction.}
We first examine whether the world model predicts feature changes after action execution. On the RLBench Close Jar validation data, cosine similarity to the true future features reaches \textbf{0.9537} and \textbf{0.9455} at $h=2$ and $h=10$, respectively, compared with \textbf{0.7278} and \textbf{0.6921} for copying the current features. In the visualization sequence, the predicted latent trajectory follows the changes in the true future features more closely than copy-current (Figure~\ref{fig:wm_latent_tracking_main}). These results show that the world model captures feature changes during execution in the frozen representation space, providing a basis for evaluating candidate consequences. \textbf{See Appendix~\ref{app:latent_wm_feature_similarity_close_jar} and the supplementary videos for dual-view feature comparisons, prediction-horizon analysis, and dynamic visualizations.}

\textbf{Candidate action evaluation.}
The evaluator achieves \textbf{97.67\%} classification accuracy in distinguishing task-progressing trajectories from failed, wrong-direction, or counterfactual trajectories. We further examine the relationship between candidate scores and execution outcomes during placement in RLBench Place Cups (Figure~\ref{fig:place_cups_selection_main}). Under the same observation, the correct-placement candidate and a wrong-placement candidate with its target shifted along negative $y$ receive logged diagnostic scores $J_{\log}$ of \textbf{0.8001} and \textbf{0.7946}, respectively. Their corresponding rollouts show successful placement and incorrect placement ending in failure, so the score ordering agrees with the task outcomes. This example illustrates why action consequences matter: an executable motion can continue moving the cup while deviating from the language-specified goal. \textbf{See Appendix~\ref{app:wm-evaluator-guidance} and the supplementary video for candidate construction, diagnostic-score definitions, full rollouts, and world-model prediction analysis; additional RLBench rollouts are provided in Appendix~\ref{app:rlbench_qualitative}.}

\section{Conclusion}
\label{sec:conclusion}

In this paper, we presented \textbf{RoboAct-WorldVLA}, a consequence-aware VLA framework that guides action generation with a latent action-understanding world model. By predicting the future latent effects of candidate actions and evaluating them with a language-aligned action-value scorer, RoboAct-WorldVLA selects actions based on anticipated task progress rather than imitation likelihood alone. Experiments on RLBench, ManiSkill3, and real-world manipulation show consistent improvements across flow-based and open-source VLA generators. These results support the use of RoboAct-CLIP's pretrained action understanding to guide action selection and policy improvement through latent consequence prediction and language-aligned action-value evaluation.

\FloatBarrier
\section*{LLM Usage Statement}
We used ChatGPT to assist with language polishing and translation of the manuscript, and ChatGPT-assisted coding to help develop the experimental code. The authors take full responsibility for the final content of the paper and the experimental code.

{\small
\bibliographystyle{ieeenat_fullname}
\bibliography{references}

@article{xiaomi2026robotics0,
  title         = {Xiaomi-Robotics-0: An Open-Sourced Vision-Language-Action Model with Real-Time Execution},
  author        = {Cai, Rui and Guo, Jun and He, Xinze and Jin, Piaopiao and Li, Jie and Lin, Bingxuan and Liu, Futeng and Liu, Wei and Ma, Fei and Ma, Kun and others},
  journal       = {arXiv preprint arXiv:2602.12684},
  year          = {2026},
}

@article{pi05_2025,
  title         = {{$\pi_{0.5}$}: a Vision-Language-Action Model with
Open-World Generalization},
  author        = {{Physical Intelligence} and Black, Kevin and Brown, Noah and Darpinian, James and Dhabalia, Karan and Driess, Danny and Esmail, Adnan and Equi, Michael and Finn, Chelsea and Fusai, Niccolo and others},
  journal       = {arXiv preprint arXiv:2504.16054},
  year          = {2025},
}

@article{openvlaoft2025,
      title={Fine-Tuning Vision-Language-Action Models: Optimizing Speed and Success},
      author={Kim, Moo Jin and Finn, Chelsea and Liang, Percy},
      journal={arXiv preprint arXiv:2502.19645},
      year={2025},
}

@inproceedings{flower2025,
    author = {Moritz Reuss and Hongyi Zhou and Marcel R{\"u}hle and {\"O}mer Erdin{\c{c}} Ya{\u{g}}murlu and Fabian Otto and Rudolf Lioutikov},
    title = {{FLOWER}: Democratizing Generalist Robot Policies with Efficient Vision-Language-Flow Models},
    booktitle = {Proceedings of The 9th Conference on Robot Learning},
    year = {2025}
}

@article{dexvla2025,
  title={{DexVLA}: Vision-Language Model with Plug-In Diffusion Expert for General Robot Control},
  author={Wen, Junjie and Zhu, Yichen and Li, Jinming and Tang, Zhibin and Shen, Chaomin and Feng, Feifei},
  journal={arXiv preprint arXiv:2502.05855},
  year={2025}
}

@article{hybridflow2026,
  title={HybridFlow: A Two-Step Generative Policy for Robotic Manipulation},
  author={Dong, Zhenchen and Fu, Jinna and Wu, Jiaming and Yu, Shengyuan and Chen, Fulin and Liu, Yide},
  journal={arXiv preprint arXiv:2602.13718},
  year={2026}
}

@article{reflectiveplanning2025,
  title={Reflective planning: Vision-language models for multi-stage long-horizon robotic manipulation},
  author={Feng, Yunhai and Han, Jiaming and Yang, Zhuoran and Yue, Xiangyu and Levine, Sergey and Luo, Jianlan},
  journal={arXiv preprint arXiv:2502.16707},
  year={2025}
}

@article{robohorizon2025,
  title={Robohorizon: An llm-assisted multi-view world model for long-horizon robotic manipulation},
  author={Chen, Zixuan and Huo, Jing and Chen, Yangtao and Gao, Yang},
  journal={arXiv preprint arXiv:2501.06605},
  year={2025}
}

@article{playworld2026,
  title={Playworld: Learning robot world models from autonomous play},
  author={Yin, Tenny and Mei, Zhiting and Zheng, Zhonghe and Yamane, Miyu and Wang, David and Sceats, Jade and Bateman, Samuel M and Zha, Lihan and Badithela, Apurva and Shorinwa, Ola and others},
  journal={arXiv preprint arXiv:2603.09030},
  year={2026}
}

@article{mola2026,
  title={From Imagined Futures to Executable Actions: Mixture of Latent Actions for Robot Manipulation},
  author={Li, Yajie and Zhang, Bozhou and Gu, Chun and Ma, Zipei and Zhang, Jiahui and Deng, Jiankang and Zhu, Xiatian and Zhang, Li},
  journal={arXiv preprint arXiv:2605.12167},
  year={2026}
}

@article{ctrlworld2025,
  title={Ctrl-world: A controllable generative world model for robot manipulation},
  author={Guo, Yanjiang and Shi, Lucy Xiaoyang and Chen, Jianyu and Finn, Chelsea},
  journal={arXiv preprint arXiv:2510.10125},
  year={2025},
}

@article{flare2025,
  title         = {{FLARE}: Robot Learning with Implicit World Modeling},
  author={Zheng, Ruijie and Wang, Jing and Reed, Scott and Bjorck, Johan and Fang, Yu and Hu, Fengyuan and Jang, Joel and Kundalia, Kaushil and Lin, Zongyu and Magne, Loic and others},
  journal={arXiv preprint arXiv:2505.15659},
  year={2025}
}

@article{world4rl2025,
  title         = {World4RL: Diffusion World Models for Policy Refinement with Reinforcement Learning for Robotic Manipulation},
  author={Jiang, Zhennan and Liu, Kai and Qin, Yuxin and Tian, Shuai and Zheng, Yupeng and Zhou, Mingcai and Yu, Chao and Li, Haoran and Zhao, Dongbin},
  journal={arXiv preprint arXiv:2509.19080},
  year={2025}
}

@article{pointworld2026,
  title         = {PointWorld: Scaling 3D World Models for In-The-Wild Robotic Manipulation},
  author={Huang, Wenlong and Chao, Yu-Wei and Mousavian, Arsalan and Liu, Ming-Yu and Fox, Dieter and Mo, Kaichun and Fei-Fei, Li},
  journal={arXiv preprint arXiv:2601.03782},
  year={2026}
}

@article{univla2025,
  title         = {UniVLA: Learning to Act Anywhere with Task-Centric Latent Actions},
  author={Bu, Qingwen and Yang, Yanting and Cai, Jisong and Gao, Shenyuan and Ren, Guanghui and Yao, Maoqing and Luo, Ping and Li, Hongyang},
  journal={arXiv preprint arXiv:2505.06111},
  year={2025}
}

@article{starevla2025,
  title         = {{STARE-VLA}: Progressive Stage-Aware Reinforcement for Fine-Tuning Vision-Language-Action Models},
  author        = {Xu, Feng and Zhai, Guangyao and Kong, Xin and Fu, Tingzhong and Gordon, Daniel FN and An, Xueli and Busam, Benjamin},
  journal       = {arXiv preprint arXiv:2512.05107},
  year          = {2025},
}

@article{pairvla2026,
  title         = {What to Ignore, What to React: Visually Robust RL Fine-Tuning of VLA Models},
  author={Peng, Yuanfang and Fu, Jingjing and Zhang, Chuheng and Zhao, Li and Bian, Jiang and Liu, Mingyu and Zhang, Ling and Zhang, Jun and Wang, Rui},
  journal={arXiv preprint arXiv:2605.13105},
  year={2026}
}

@inproceedings{guo2025improving,
  title={Improving vision-language-action model with online reinforcement learning}

,
  author={Guo, Yanjiang and Zhang, Jianke and Chen, Xiaoyu and Ji, Xiang and Wang, Yen-Jen and Hu, Yucheng and Chen, Jianyu},
  booktitle={2025 IEEE International Conference on Robotics and Automation (ICRA)},
  pages={15665--15672},
  year={2025},
  organization={IEEE}
}

@inproceedings{shridhar2023perceiver,
  title={Perceiver-actor: A multi-task transformer for robotic manipulation},
  author={Shridhar, Mohit and Manuelli, Lucas and Fox, Dieter},
  booktitle={Conference on Robot Learning},
  pages={785--799},
  year={2023},
  organization={PMLR}
}

@inproceedings{goyal2023rvt,
  title={Rvt: Robotic view transformer for 3d object manipulation},
  author={Goyal, Ankit and Xu, Jie and Guo, Yijie and Blukis, Valts and Chao, Yu-Wei and Fox, Dieter},
  booktitle={Conference on Robot Learning},
  pages={694--710},
  year={2023},
  organization={PMLR}
}

@article{goyal2024rvt,
  title={Rvt-2: Learning precise manipulation from few demonstrations},
  author={Goyal, Ankit and Blukis, Valts and Xu, Jie and Guo, Yijie and Chao, Yu-Wei and Fox, Dieter},
  journal={arXiv preprint arXiv:2406.08545},
  year={2024}
}

@article{fang2025sam2act,
  title={Sam2act: Integrating visual foundation model with a memory architecture for robotic manipulation},
  author={Fang, Haoquan and Grotz, Markus and Pumacay, Wilbert and Wang, Yi Ru and Fox, Dieter and Krishna, Ranjay and Duan, Jiafei},
  journal={arXiv preprint arXiv:2501.18564},
  year={2025}
}

@article{li2026bridgevla,
  title={Bridgevla: Input-output alignment for efficient 3d manipulation learning with vision-language models},
  author={Li, Peiyan and Chen, Yixiang and Wu, Hongtao and Ma, Xiao and Wu, Xiangnan and Huang, Yan and Wang, Liang and Kong, Tao and Tan, Tieniu},
  journal={Advances in Neural Information Processing Systems},
  volume={38},
  pages={63635--63673},
  year={2025}
}

@inproceedings{hou2025dita,
  title={Dita: Scaling diffusion transformer for generalist vision-language-action policy},
  author={Hou, Zhi and Zhang, Tianyi and Xiong, Yuwen and Duan, Haonan and Pu, Hengjun and Tong, Ronglei and Zhao, Chengyang and Zhu, Xizhou and Qiao, Yu and Dai, Jifeng and others},
  booktitle={Proceedings of the IEEE/CVF International Conference on Computer Vision},
  pages={7686--7697},
  year={2025}
}

@article{kim2024openvla,
  title={Openvla: An open-source vision-language-action model},
  author={Kim, Moo Jin and Pertsch, Karl and Karamcheti, Siddharth and Xiao, Ted and Balakrishna, Ashwin and Nair, Suraj and Rafailov, Rafael and Foster, Ethan and Lam, Grace and Sanketi, Pannag and others},
  journal={arXiv preprint arXiv:2406.09246},
  year={2024}
}

@article{li2024cogact,
  title={Cogact: A foundational vision-language-action model for synergizing cognition and action in robotic manipulation},
  author={Li, Qixiu and Liang, Yaobo and Wang, Zeyu and Luo, Lin and Chen, Xi and Liao, Mozheng and Wei, Fangyun and Deng, Yu and Xu, Sicheng and Zhang, Yizhong and others},
  journal={arXiv preprint arXiv:2411.19650},
  year={2024}
}

@article{roboactclip,
  title = {{RoboAct-CLIP}: Video-Driven Pre-training of Atomic Action Understanding for Robotics},
  author = {Zhang, Zhiyuan and He, Yuxin and Sun, Yong and Shi, Junyu and Liu, Lijiang and Nie, Qiang},
  journal = {arXiv preprint arXiv:2504.02069},
  year = {2025},
  url = {https://arxiv.org/abs/2504.02069}
}

@article{spatialvla2025,
  title = {{SpatialVLA}: Exploring Spatial Representations for {Visual-Language-Action} Model},
  author = {Qu, Delin and Song, Haoming and Chen, Qizhi and Yao, Yuanqi and Ye, Xinyi and Ding, Yan and Wang, Zhigang and Gu, JiaYuan and Zhao, Bin and Wang, Dong and Li, Xuelong},
  journal = {arXiv preprint arXiv:2501.15830},
  year = {2025},
  doi = {10.48550/arXiv.2501.15830},
  url = {https://arxiv.org/abs/2501.15830}
}

@article{lawam2026,
  title = {{LaWAM}: Latent World Action Models for Efficient Dynamics-Aware Robot Policies},
  author = {Chen, Jialei and Wang, Kai and Chen, Kang and Chen, Shuaihang and Gao, Feng and Tang, Wenhao and Li, Zhiyuan and Liu, Weilin and Yao, Zhuyu and Li, Boxun and Xu, Yuanbo and Yu, Chao},
  journal = {arXiv preprint arXiv:2606.15768},
  year = {2026},
  url = {https://arxiv.org/abs/2606.15768}
}

@article{cosmospolicy2026,
  title = {{Cosmos Policy}: Fine-Tuning Video Models for Visuomotor Control and Planning},
  author = {Kim, Moo Jin and Gao, Yihuai and Lin, Tsung-Yi and Lin, Yen-Chen and Ge, Yunhao and Lam, Grace and Liang, Percy and Song, Shuran and Liu, Ming-Yu and Finn, Chelsea and Gu, Jinwei},
  journal = {arXiv preprint arXiv:2601.16163},
  year = {2026},
  url = {https://arxiv.org/abs/2601.16163}
}

@article{gwm2026,
  title = {Grounded World Model for Semantically Generalizable Planning},
  author = {Li, Quanyi and Feng, Lan and Zhang, Haonan and Li, Wuyang and Wang, Letian and Alahi, Alexandre and Soh, Harold},
  journal = {arXiv preprint arXiv:2604.11751},
  year = {2026},
  url = {https://arxiv.org/abs/2604.11751}
}

@article{tau0wm2026,
  title = {{$\tau_0$-WM}: A Unified Video-Action World Model for Robotic Manipulation},
  author = {Zhou, Pengfei and Chen, Shengcong and Chen, Di and Wang, Jiaxu and Jin, Rongjun and Zhu, Bingwen and Pan, Yike and Gu, Songen and Wang, Kuanning and Nan, Shufeng and Qiu, Xingyu and Qiu, Chenhao and Yang, Pu and Cai, Yunuo and Gao, Jianxiong and Li, Yifan and Fu, Yanwei and Yue, Xiangyu and Chen, Zhi and Luo, Jianlan},
  journal = {arXiv preprint arXiv:2606.01027},
  year = {2026},
  url = {https://arxiv.org/abs/2606.01027}
}

@article{simplevlarl2025,
  title = {{SimpleVLA-RL}: Scaling {VLA} Training via Reinforcement Learning},
  author = {Li, Haozhan and Zuo, Yuxin and Yu, Jiale and Zhang, Yuhao and Yang, Zhaohui and Zhang, Kaiyan and Zhu, Xuekai and Zhang, Yuchen and Chen, Tianxing and Cui, Ganqu and Wang, Dehui and Luo, Dingxiang and Fan, Yuchen and Sun, Youbang and Zeng, Jia and Pang, Jiangmiao and Zhang, Shanghang and Wang, Yu and Mu, Yao and Zhou, Bowen and Ding, Ning},
  journal = {arXiv preprint arXiv:2509.09674},
  year = {2025},
  url = {https://arxiv.org/abs/2509.09674}
}

@article{pirl2025,
  title = {{$\pi_{\texttt{RL}}$}: Online {RL} Fine-tuning for Flow-based Vision-Language-Action Models},
  author = {Chen, Kang and Liu, Zhihao and Zhang, Tonghe and Guo, Zhen and Xu, Si and Lin, Hao and Zang, Hongzhi and Li, Xiang and Zhang, Quanlu and Yu, Zhaofei and Fan, Guoliang and Huang, Tiejun and Wang, Yu and Yu, Chao},
  journal = {arXiv preprint arXiv:2510.25889},
  year = {2025},
  url = {https://arxiv.org/abs/2510.25889}
}

@article{pistar06,
  title = {{$\pi^{*}_{0.6}$}: a {VLA} That Learns From Experience},
  author = {{Physical Intelligence} and Amin, Ali and Aniceto, Raichelle and Balakrishna, Ashwin and Black, Kevin and Conley, Ken and Connors, Grace and Darpinian, James and Dhabalia, Karan and DiCarlo, Jared and Driess, Danny and others},
  journal = {arXiv preprint arXiv:2511.14759},
  year = {2025},
  url = {https://arxiv.org/abs/2511.14759}
}

@article{vlarft2025,
  title = {{VLA-RFT}: Vision-Language-Action Reinforcement Fine-tuning with Verified Rewards in World Simulators},
  author = {Li, Hengtao and Ding, Pengxiang and Suo, Runze and Wang, Yihao and Ge, Zirui and Zang, Dongyuan and Yu, Kexian and Sun, Mingyang and Zhang, Hongyin and Wang, Donglin and Su, Weihua},
  journal = {arXiv preprint arXiv:2510.00406},
  year = {2025},
  url = {https://arxiv.org/abs/2510.00406}
}

@article{tgmvla2026,
  title = {{TGM-VLA}: Task-Guided Mixup for Sampling-Efficient and Robust Robotic Manipulation},
  author = {Pu, Fanqi and Jiang, Lei and Yang, Wenming},
  journal = {arXiv preprint arXiv:2603.00615},
  year = {2026},
  url = {https://arxiv.org/abs/2603.00615}
}

@article{james2020rlbench,
  title = {{RLBench}: The Robot Learning Benchmark \& Learning Environment},
  author = {James, Stephen and Ma, Zicong and Rovick Arrojo, David and Davison, Andrew J.},
  journal = {IEEE Robotics and Automation Letters},
  year = {2020},
  url = {https://arxiv.org/abs/1909.12271}
}

@article{tao2025maniskill3,
  title = {{ManiSkill3}: {GPU} Parallelized Robotics Simulation and Rendering for Generalizable Embodied {AI}},
  author = {Stone Tao and Fanbo Xiang and Arth Shukla and Yuzhe Qin and Xander Hinrichsen and Xiaodi Yuan and Chen Bao and Xinsong Lin and Yulin Liu and Tse-kai Chan and Yuan Gao and Xuanlin Li and Tongzhou Mu and Nan Xiao and Arnav Gurha and Viswesh Nagaswamy Rajesh and Yong Woo Choi and Yen-Ru Chen and Zhiao Huang and Roberto Calandra and Rui Chen and Shan Luo and Hao Su},
  journal = {Robotics: Science and Systems},
  year = {2025},
  url = {https://arxiv.org/abs/2410.00425}
}

@inproceedings{he2026towards,
  title = {Towards Exploratory and Focused Manipulation with Bimanual Active Perception: A New Problem, Benchmark and Strategy},
  author = {He, Yuxin and Zhang, Ruihao and Shen, Tianao and Liu, Cheng and Nie, Qiang},
  booktitle = {IEEE International Conference on Robotics and Automation (ICRA)},
  year = {2026},
  url = {https://arxiv.org/abs/2602.01939}
}

@article{fang2023rh20t,
  title = {{RH20T}: A Comprehensive Robotic Dataset for Learning Diverse Skills in One-Shot},
  author = {Fang, Hao-Shu and Fang, Hongjie and Tang, Zhenyu and Liu, Jirong and Wang, Chenxi and Wang, Junbo and Zhu, Haoyi and Lu, Cewu},
  journal = {arXiv preprint arXiv:2307.00595},
  year = {2023},
  url = {https://arxiv.org/abs/2307.00595}
}

@inproceedings{walke2023bridgedata,
  title = {{BridgeData V2}: A Dataset for Robot Learning at Scale},
  author = {Walke, Homer Rich and Black, Kevin and Zhao, Tony Z. and Vuong, Quan and Zheng, Chongyi and Hansen-Estruch, Philippe and He, Andre Wang and Myers, Vivek and Kim, Moo Jin and Du, Max and Lee, Abraham and Fang, Kuan and Finn, Chelsea and Levine, Sergey},
  booktitle = {Proceedings of The 7th Conference on Robot Learning},
  pages = {1723--1736},
  year = {2023},
  volume = {229},
  series = {Proceedings of Machine Learning Research},
  publisher = {PMLR},
  url = {https://proceedings.mlr.press/v229/walke23a.html}
}

@article{hu2021lora,
  title = {{LoRA}: Low-Rank Adaptation of Large Language Models},
  author = {Hu, Edward J. and Shen, Yelong and Wallis, Phillip and Allen-Zhu, Zeyuan and Li, Yuanzhi and Wang, Shean and Wang, Lu and Chen, Weizhu},
  journal = {arXiv preprint arXiv:2106.09685},
  year = {2021},
  url = {https://arxiv.org/abs/2106.09685}
}

@article{raffel2020t5,
  title = {Exploring the Limits of Transfer Learning with a Unified Text-to-Text Transformer},
  author = {Raffel, Colin and Shazeer, Noam and Roberts, Adam and Lee, Katherine and Narang, Sharan and Matena, Michael and Zhou, Yanqi and Li, Wei and Liu, Peter J.},
  journal = {Journal of Machine Learning Research},
  volume = {21},
  number = {140},
  pages = {1--67},
  year = {2020},
  url = {https://www.jmlr.org/papers/v21/20-074.html}
}

@article{lipman2022flowmatching,
  title = {Flow Matching for Generative Modeling},
  author = {Lipman, Yaron and Chen, Ricky T. Q. and Ben-Hamu, Heli and Nickel, Maximilian and Le, Matt},
  journal = {arXiv preprint arXiv:2210.02747},
  year = {2022},
  url = {https://arxiv.org/abs/2210.02747}
}
}

\onecolumn
\raggedbottom
\appendix
\begin{center}
  {\Large\bfseries Supplementary Material\par}
\end{center}
\section{Architectures and Training Details}
\label{app:architecture_details}

This appendix details the latent world model $W_\psi$, the language-aligned evaluator $G_\omega$, and the generator optimization used in Fig.~\ref{fig:roboact_worldvla_framework}. It complements the inference and reinforcement-learning procedure in Section~\ref{sec:method}.

\subsection{World Model Architecture and Training}
\label{app:wm_details}

\paragraph{Frozen representations.}
For observation history $o_{t-L+1:t}$ and instruction $\ell$, we extract
\begin{equation}
    z_t=E_\phi(o_{t-L+1:t},\ell),\qquad
    b_t=B(I_t^{\mathrm{ext}},I_t^{\mathrm{wrist}}),
\end{equation}
where $o_t=\{I_t^{\mathrm{ext}},I_t^{\mathrm{wrist}},q_t\}$. The RoboAct-CLIP encoder $E_\phi$ and visual encoder $B$ remain frozen. The world model operates on six feature types: subject, action, object, fused, external-view visual, and wrist-view visual features. The fused representation combines vision and language information.

\begin{figure}[!htb]
    \centering
    \includegraphics[width=\textwidth]{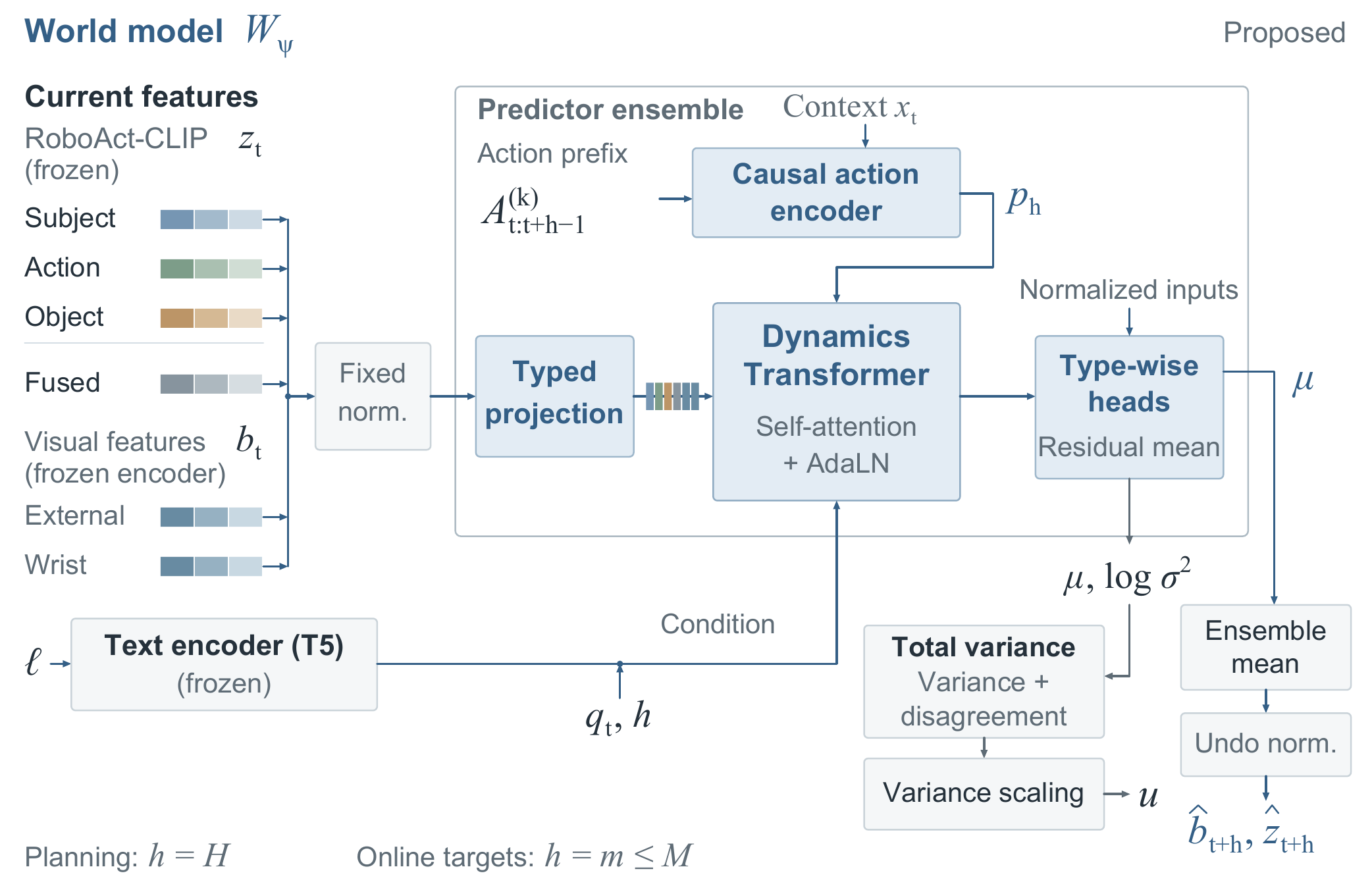}
    \caption{\textbf{Architecture of the latent world model.} Subject, action, object, fused, and two-view visual features are projected into typed tokens. An ordered action prefix, robot state, and frozen T5 text features condition their interaction through AdaLN. Type-specific residual Gaussian heads predict the same feature spaces as the frozen encoders. Independently trained predictors provide ensemble means and total variance; fixed normalization is inverted for the feature outputs, while held-out variance scaling yields scalar $u$. The Normalized inputs port reuses current standardized features for residual prediction. Planning queries $h=H$. Online targets use the actually executed prefix of length $h=m\le M$. Each query directly predicts the endpoint representation for its supplied action prefix.}
    \label{fig:app_world_model_architecture}
\end{figure}

\paragraph{Candidate-conditioned endpoint prediction.}
Figure~\ref{fig:app_world_model_architecture} shows the architecture. Fixed feature normalization and type-specific projections convert the current features into typed tokens. A causal action-prefix encoder represents the ordered actions $A_{t,h}$. Together with robot state $q_t$, frozen T5~\cite{raffel2020t5} text features, and the prefix length $h$, it conditions Transformer self-attention blocks through adaptive layer normalization (AdaLN). Type-specific residual Gaussian heads predict means and log variances in the normalized feature spaces, using the current normalized features as the residual reference. Each call to Eq.~\eqref{eq:wm_prefix} predicts the endpoint of the supplied action prefix. Planning uses $A_{t,H}=A_t$ and $h=H$; online feature supervision uses the actually executed prefix and its observed endpoint.

\paragraph{Ensemble prediction and uncertainty.}
Independently trained predictors produce ensemble means and total variance. For a given normalized feature type, let $\mu_e$ and $\sigma_e^2$ denote the mean and variance from ensemble member $e$, and let $E$ be the number of members. The ensemble combines within-member variance and disagreement between member means:
\begin{equation}
\label{eq:wm_ensemble}
    \bar\mu=\frac{1}{E}\sum_{e=1}^{E}\mu_e,\qquad
    v_{\mathrm{total}}=\frac{1}{E}\sum_{e=1}^{E}\sigma_e^2
    +\frac{1}{E}\sum_{e=1}^{E}(\mu_e-\bar\mu)^2.
\end{equation}
The variance expression is applied elementwise. Fixed normalization is inverted to return the predicted features to the frozen encoders' feature spaces. Held-out variance scaling produces the scalar uncertainty $u_h$ used for candidate evaluation.

\paragraph{Offline world-model objective.}
Training uses both successful and failed transitions, $\mathcal D_{\mathrm{wm}}=\mathcal D_{\mathrm{succ}}\cup\mathcal D_{\mathrm{fail}}$. Successful trajectories describe task progress, while failed trajectories provide no-progress, missed-grasp, collision, object-drop, and wrong-direction transitions. For a prefix of length $h$, the prediction targets are extracted from the corresponding observed future state using the frozen encoders. The loss is
\begin{equation}
\label{eq:wm_offline}
\begin{aligned}
    \mathcal L_{\mathrm{wm}}=\mathbb E_{\mathcal D_{\mathrm{wm}}}\big[
    &\lambda_b\underbrace{\mathcal D(\hat b_{t+h},\mathrm{sg}(b_{t+h}))}_{\mathcal L_{\mathrm{vis}}}
    +\lambda_z\underbrace{\mathcal D(\hat z_{t+h},\mathrm{sg}(z_{t+h}))}_{\mathcal L_{\mathrm{actrep}}}\\
    &+\lambda_\Delta\underbrace{\mathcal D(\hat z_{t+h}-z_t,\mathrm{sg}(z_{t+h}-z_t))}_{\mathcal L_\Delta}
    +\lambda_u\underbrace{\mathcal L_{\mathrm{unc}}(\hat b_{t+h},b_{t+h},u_h)}_{\mathcal L_{\mathrm{unc}}}\big].
\end{aligned}
\end{equation}
Here $\mathcal D$ combines cosine distance and regression loss, and $\mathrm{sg}$ denotes stop-gradient. The four terms supervise future visual prediction, future action-representation prediction, action-effect consistency, and uncertainty estimation.

\paragraph{Optional online world-model update.}
Let $m\le M$ be the number of actions actually executed from the selected chunk. We query the model with the executed prefix $A_{t,m}^{\mathrm{sel}}$ and $h=m$ to obtain $(\hat b_{t+m},\hat z_{t+m},u_m)$. The feature-prediction update compares the predicted and observed features at that same endpoint:
\begin{equation}
\label{eq:wm_online}
    \mathcal L_{\mathrm{wm}}^{\mathrm{on}}=
    \mathcal D\!\left((\hat b_{t+m},\hat z_{t+m}),
    \mathrm{sg}\!\left((b_{t+m},z_{t+m})\right)\right).
\end{equation}

\subsection{Evaluator Architecture and Training}
\label{app:evaluator_details}

\begin{figure}[!htb]
    \centering
    \includegraphics[width=\textwidth]{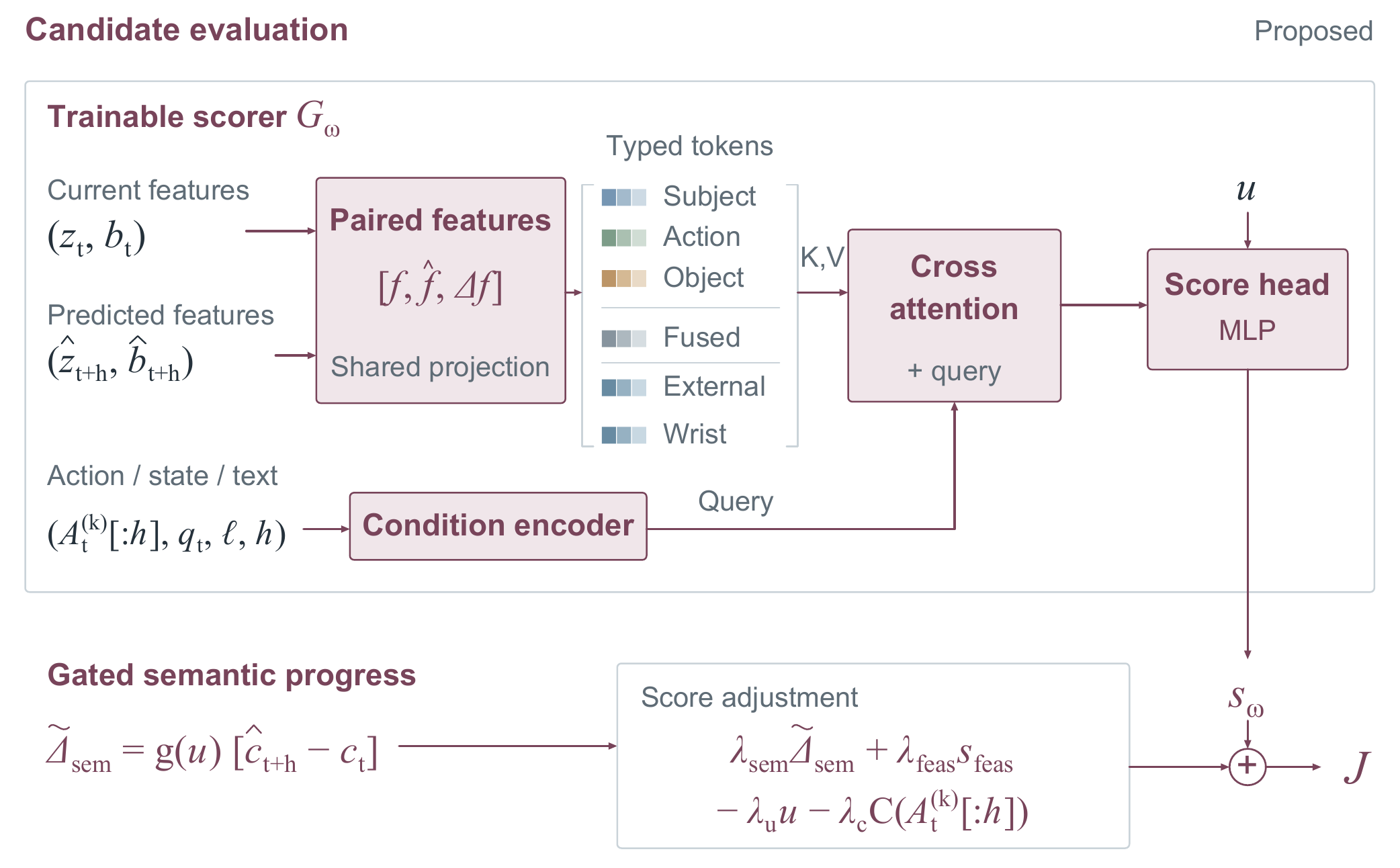}
    \caption{\textbf{Architecture of the language-aligned evaluator.} Shared within-type projections pair current and predicted features and their differences into six transition tokens. A query encodes the action prefix, robot state, instruction, and prefix length $h$. Cross-attention retains a query residual; a scalar head also receives uncertainty and produces $s_\omega$. The external adjustment preserves $J=s_\omega+\lambda_{\rm sem}\widetilde\Delta_{\rm sem}+\lambda_{\rm feas}s_{\rm feas}-\lambda_u u-\lambda_c C(A)$, with uncertainty-gated future-minus-current semantic alignment. All candidates share one $G_\omega$.}
    \label{fig:app_evaluator_architecture}
\end{figure}

\paragraph{Transition tokens and candidate query.}
Figure~\ref{fig:app_evaluator_architecture} shows the evaluator. Shared within-type projections combine each type's current feature, predicted feature, and feature difference into a transition token, giving six tokens in total. A query encodes the action prefix, robot state, instruction, and prefix length $h$. Cross-attention over the transition tokens retains a query residual. A scalar head also receives the prediction uncertainty and outputs the base score
\begin{equation}
\label{eq:evaluator_base}
\begin{aligned}
    s_{\omega,h}^{(k)}=G_\omega(&z_t,b_t,\hat z_{t+h}^{(k)},\hat b_{t+h}^{(k)},
    A_{t,h}^{(k)},q_t,\ell,h,u_h^{(k)}).
\end{aligned}
\end{equation}
All candidates share the same evaluator. During planning, $s_\omega^{(k)}=s_{\omega,H}^{(k)}$ and $u^{(k)}=u_H^{(k)}$. The base score is combined with the semantic, feasibility, uncertainty, and action-regularization terms in Eq.~\eqref{eq:final_action_value} to obtain the final value $J^{(k)}$ used for selection and reinforcement learning.

\paragraph{Semantic progress signal.}
RoboAct-CLIP's pretrained action--text alignment provides a semantic compatibility signal. Using its frozen visual/action and language projections, $\Phi_v$ and $\Phi_l$, we compute
\begin{equation}
\label{eq:semantic_progress}
\begin{aligned}
    c_t&=\cos(\Phi_v(b_t,z_t),\Phi_l(\ell)),\\
    \hat c_{t+H}^{(k)}&=\cos\!\big(\Phi_v(\hat b_{t+H}^{(k)},\hat z_{t+H}^{(k)}),\Phi_l(\ell)\big),\\
    \Delta_{\mathrm{sem}}^{(k)}&=\hat c_{t+H}^{(k)}-c_t.
\end{aligned}
\end{equation}
A positive value indicates increased action--language alignment with the task instruction.

Uncertain predictions are downweighted by
\begin{equation}
\label{eq:semantic_gate}
    \widetilde\Delta_{\mathrm{sem}}^{(k)}=
    \sigma\!\left(\frac{\tau_u-u^{(k)}}{T_u}\right)\Delta_{\mathrm{sem}}^{(k)},
\end{equation}
where $\sigma$ is the sigmoid function, $\tau_u$ is the uncertainty threshold, and $T_u$ controls the gate's temperature. In Eq.~\eqref{eq:final_action_value}, $s_{\mathrm{feas}}^{(k)}$ estimates action feasibility, while $C(A_t^{(k)})$ penalizes large or unsmooth actions.

\paragraph{Offline evaluator objective.}
The evaluator is trained with successful, failed, and counterfactual candidates:
\begin{equation}
\label{eq:evaluator_offline}
\begin{aligned}
\mathcal L_{\mathrm{eval}}^{\mathrm{off}}
=&\underbrace{\mathrm{BCE}(J,y_{\mathrm{good}})}_{\mathcal L_{\mathrm{bin}}}
+\lambda_r\underbrace{\max(0,\delta_{\mathrm{rank}}-J^++J^-)}_{\mathcal L_{\mathrm{rank}}}\\
&+\lambda_p\underbrace{\|\sigma(s_{\mathrm{prog}})-p_t\|_1}_{\mathcal L_{\mathrm{prog}}}
+\lambda_m\underbrace{\|\widetilde\Delta_{\mathrm{sem}}-\mathrm{sg}(\Delta_{\mathrm{sem}}^{\mathrm{true}})\|_1}_{\mathcal L_{\mathrm{sem}}}.
\end{aligned}
\end{equation}
The four terms correspond to good/bad action classification, preference ranking with margin $\delta_{\mathrm{rank}}$, trajectory progress regression, and semantic calibration using true future features when available. Here $s_{\mathrm{prog}}$ is the progress-prediction score supervised by the trajectory-progress target $p_t$. During online training, environment feedback refines the final value using the temporal-difference objective in Eq.~\eqref{eq:evaluator_td}.

\subsection{Training Procedure and Policy Optimization}
\label{app:policy_details}

\paragraph{Two-stage training procedure.}
RoboAct-WorldVLA is trained in two stages. During offline training, the generator learns from demonstrations, the world model learns candidate-conditioned future features from successful and failed transitions, and the evaluator learns from successful, failed, and counterfactual candidates. During online fine-tuning, the system executes selected action prefixes and collects transitions and rewards to update the evaluator and improve the policy. The world model can optionally be refined using the observed transitions. The RoboAct-CLIP encoder remains frozen throughout both stages. Algorithm~\ref{alg:training} summarizes the procedure.

\begin{algorithm}[H]
\caption{Training Procedure of RoboAct-WorldVLA}
\label{alg:training}
\small
\begin{algorithmic}[1]
\REQUIRE Frozen encoders; generator $\pi_\theta$, world model $W_\psi$, and evaluator $G_\omega$; demonstrations, successful and failed transitions, and counterfactual candidates; $K$, $H$, and $M\le H$.
\ENSURE Trained generator, world model, and evaluator.
\STATE Keep the encoders frozen; for a VLA generator, update only its LoRA modules, adapters, and action head.
\STATE \textbf{Stage 1: Offline training}
\STATE Train the generator on demonstrations using Eq.~\eqref{eq:generator_offline} or Eq.~\eqref{eq:generator_vla}.
\STATE Train the world model on successful and failed transitions using Eq.~\eqref{eq:wm_offline}, with future-feature targets from frozen encoders.
\STATE Train the evaluator on successful, failed, and counterfactual candidates using Eq.~\eqref{eq:evaluator_offline}.
\STATE \textbf{Stage 2: Online fine-tuning}
\WHILE{the online training budget remains}
    \STATE Obtain current features $z_t,b_t$, robot state $q_t$, and instruction $\ell$.
    \STATE Sample $K$ candidate action chunks $\{A_t^{(k)}\}_{k=1}^{K}$ of length $H$ from $\pi_\theta$.
    \STATE Predict each candidate's future features and uncertainty using Eq.~\eqref{eq:wm_prefix} with $h=H$.
    \STATE Compute $J^{(k)}$ using Eq.~\eqref{eq:final_action_value} and select $k^\star=\arg\max_k J^{(k)}$.
    \STATE Execute the selected prefix, recording its actual length $m\le M$, observed transition, and environment reward.
    \STATE Compute $r_t$ using Eq.~\eqref{eq:interaction_reward}; form the evaluator and policy-improvement terms from the collected experience and value estimates.
    \IF{online world-model updates are enabled}
        \STATE Query $W_\psi$ with the executed prefix $A_{t,m}^{\mathrm{sel}}$ and $h=m$.
        \STATE Form $\mathcal L_{\mathrm{wm}}^{\mathrm{on}}$ using the observed endpoint features in Eq.~\eqref{eq:wm_online}.
    \ENDIF
    \STATE Update trainable parameters using Eq.~\eqref{eq:online_objective}, including the corresponding generator objective, optional world-model term, and offline stabilization.
    \STATE Proceed to the next interaction.
\ENDWHILE
\end{algorithmic}
\end{algorithm}

\paragraph{Flow-based generator.} We use flow matching~\cite{lipman2022flowmatching}.
Let $A_t^{\mathrm{demo}}$ be the demonstrated action chunk, $x_1=A_t^{\mathrm{demo}}$, $x_0\sim\mathcal N(0,I)$, and $\tau\sim\mathcal U(0,1)$. We define $x_\tau=(1-\tau)x_0+\tau x_1$, $d^\star=x_1-x_0$, and predict $d_\theta=f_\theta(x_\tau,\tau,z_t,b_t,q_t,\ell)$. The offline generator loss is
\begin{equation}
\label{eq:generator_offline}
\begin{aligned}
\mathcal L_{\mathrm{gen}}^{\mathrm{off}}=
&\underbrace{\|d_\theta-d^\star\|_2^2}_{\mathcal L_{\mathrm{FM}}}
+\lambda_a\underbrace{\|\hat A_t-A_t^{\mathrm{demo}}\|_1}_{\mathcal L_{\mathrm{act}}}\\
&+\lambda_s\underbrace{\sum_{i=1}^{H-1}\|\hat a_{t+i}-\hat a_{t+i-1}\|_2^2}_{\mathcal L_{\mathrm{smooth}}}.
\end{aligned}
\end{equation}
The three terms correspond to flow matching, action reconstruction, and temporal smoothness.

\paragraph{Open-source VLA adaptation.}
Each VLA retains its native observation and language interface. We fine-tune only LoRA modules, lightweight adapters, and the action head, with $\theta_{\mathrm{train}}=\{\theta_{\mathrm{LoRA}},\theta_{\mathrm{adapter}},\theta_{\mathrm{head}}\}$. Offline adaptation uses
\begin{equation}
\label{eq:generator_vla}
    \mathcal L_{\mathrm{gen}}^{\mathrm{VLA}}=
    \|\pi_\theta^{\mathrm{VLA}}(o_t,q_t,\ell)-A_t^{\mathrm{demo}}\|_1
    +\lambda_s\mathcal L_{\mathrm{smooth}}.
\end{equation}
During online fine-tuning, the same trainable modules are updated by reward-guided objectives while the main VLA backbone remains fixed. The world model and evaluator provide consequence-aware filtering and reinforcement for the proposed actions.

\paragraph{Interaction reward.}
At each interaction step, the generator proposes $K$ candidates, the world model predicts their consequences, and the evaluator selects $A_t^{\mathrm{sel}}$. After executing $m\le M$ actions, the reward is
\begin{equation}
\label{eq:interaction_reward}
\begin{aligned}
r_t=r_t^{\mathrm{env}}
&+\eta_{\mathrm{sem}}\big[\cos(\Phi_v(b_{t+m},z_{t+m}),\Phi_l(\ell))\\
&\hspace{3.7em}-\cos(\Phi_v(b_t,z_t),\Phi_l(\ell))\big]
-\eta_c C(A_t^{\mathrm{sel}}).
\end{aligned}
\end{equation}
When only benchmark rewards are used, $\eta_{\mathrm{sem}}=0$. The candidate budget $K$ is fixed during training and inference; the experiments analyze its success--latency trade-off.

\paragraph{Reward-guided generator update.}
The evaluator is updated using Eq.~\eqref{eq:evaluator_td}, and the generator is reinforced toward high-return actions. For the flow generator,
\begin{equation}
\label{eq:generator_online}
    \mathcal L_{\mathrm{gen}}^{\mathrm{RL}}=w_t\mathcal L_{\mathrm{FM}}(A_t^{\mathrm{sel}}),\qquad
    w_t=\mathrm{sg}\!\left[\exp\!\left(\widehat{\mathrm{Adv}}_t/\alpha\right)\right],
\end{equation}
where $\widehat{\mathrm{Adv}}_t$ is an advantage estimate and $\alpha$ controls the weighting temperature. For VLA generators, we use a policy-gradient objective when action log-probabilities are available, or advantage-weighted action regression otherwise.

\paragraph{Complete online objective.}
Combining policy improvement, evaluator refinement, the optional world-model update, and offline stabilization gives
\begin{equation}
\label{eq:online_objective}
\begin{aligned}
    \mathcal L_{\mathrm{online}}
    =&\lambda_g\mathcal L_{\mathrm{gen}}^{\mathrm{RL}}
    +\lambda_e\mathcal L_{\mathrm{eval}}^{\mathrm{RL}}
    +\lambda_w\mathcal L_{\mathrm{wm}}^{\mathrm{on}}
    +\lambda_s\mathcal L_{\mathrm{stab}},\\
    \mathcal L_{\mathrm{stab}}
    =&\mathcal L_{\mathrm{gen}}^{\mathrm{off}}
    +\mathcal L_{\mathrm{wm}}
    +\mathcal L_{\mathrm{eval}}^{\mathrm{off}}
    +\lambda_c C(A_t^{\mathrm{sel}}).
\end{aligned}
\end{equation}
For a VLA generator, the generator stabilization term uses the corresponding offline adaptation objective in Eq.~\eqref{eq:generator_vla}. The world model and evaluator remain part of candidate selection at deployment.

\clearpage

\section{Latent World-Model Feature Similarity on Close Jar}
\label{app:latent_wm_feature_similarity_close_jar}

We provide additional diagnostics for the latent world model used by RoboAct-WorldVLA on the RLBench Close Jar task. The diagnostic evaluates whether the world model predicts future representations that remain close to the representations extracted from true future observations. These visualizations measure future-feature prediction in the model's frozen latent space.

Table~\ref{tab:appendix_wm_feature_cosine_close_jar} reports the validation cosine similarity of the predicted future features. We also compare against a copy-current baseline, which reuses the current feature as the future prediction. The learned world model is substantially closer to the true future feature than this baseline at both short and longer prediction horizons.

For each held-out transition, we compare the ground-truth future feature with the world-model prediction. We visualize the frozen 256-dimensional visual feature by reshaping it into a $16\times16$ latent feature map. Each ground-truth/prediction pair is plotted with the same robust percentile normalization so that the color scale is comparable within the pair. The numerical cosine similarities in Table~\ref{tab:appendix_wm_feature_cosine_close_jar} are computed on the original unnormalized feature vectors.

\begin{table}[t]
\centering
\caption{Validation cosine similarity of latent world-model future-feature prediction on Close Jar. Copy-current denotes a baseline that directly uses the current latent feature as the future feature.}
\label{tab:appendix_wm_feature_cosine_close_jar}
\scriptsize
\setlength{\tabcolsep}{5.5pt}
\renewcommand{\arraystretch}{0.92}
\begin{tabular}{lcccc}
\toprule
\textbf{Task} & \makecell{WM\\$t{+}2$} & \makecell{WM\\$t{+}10$} & \makecell{Copy-current\\$t{+}2$} & \makecell{Copy-current\\$t{+}10$} \\
\midrule
Close Jar & \textbf{0.9537} & \textbf{0.9455} & 0.7278 & 0.6921 \\
\bottomrule
\end{tabular}
\end{table}

\begin{figure}[H]
\centering
\begin{minipage}[t]{0.48\textwidth}
\centering
\includegraphics[width=0.9375\linewidth]{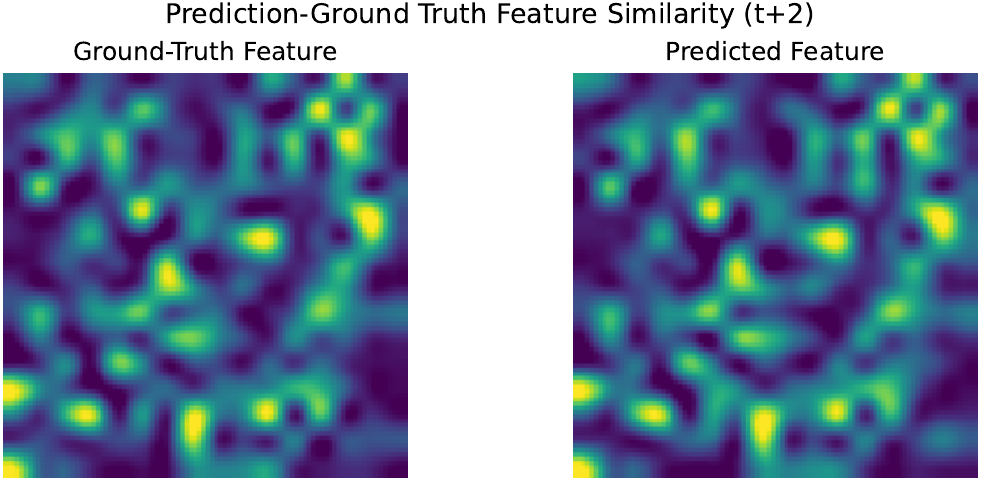}
\par\smallskip
{\small (a) External view}
\end{minipage}\hfill
\begin{minipage}[t]{0.48\textwidth}
\centering
\includegraphics[width=0.9375\linewidth]{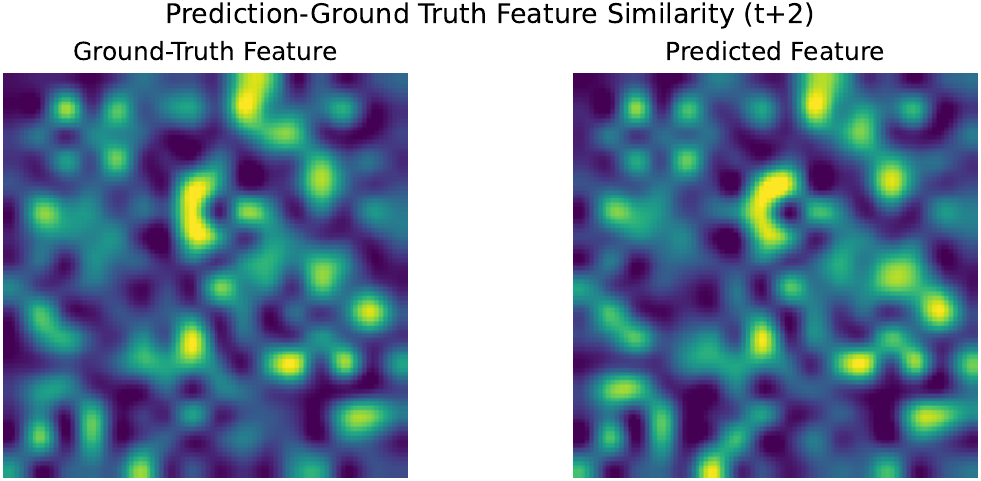}
\par\smallskip
{\small (b) Wrist view}
\end{minipage}
\caption{\textbf{Close Jar, dual-view future-feature prediction at $t+2$.} Each view compares the ground-truth future feature (left) with the world-model prediction (right) for a held-out transition. Each pair uses shared robust percentile normalization to qualitatively visualize feature-space agreement.}
\label{fig:appendix_wm_close_jar_feature_similarity}
\end{figure}

\section{Qualitative Example of World-Model-Guided Action Selection}
\label{app:wm-evaluator-guidance}

This appendix provides a concrete example of how RoboAct-WorldVLA uses predicted
action consequences to guide action generation.  We follow the notation in
Sec.~\ref{sec:method}.  At time $t$, the frozen RoboAct-CLIP encoder provides
the latent action-understanding representation $z_t$, the frozen visual encoder
provides raw visual features $b_t$, and the policy observes the robot state
$q_t$ and language instruction $\ell$.  The action generator proposes candidate
action segments $A_t^{(k)}$, and the latent world model predicts their future
representations:
\begin{equation}
    (\hat{b}_{t+H}^{(k)},\hat{z}_{t+H}^{(k)},u^{(k)})
    =W_{\psi}(z_t,b_t,q_t,A_{t,H}^{(k)},\ell,H).
\end{equation}
The language-aligned action-value evaluator then scores each predicted
consequence:
\begin{equation}
\begin{aligned}
    s_\omega^{(k)}=&G_{\omega}(z_t,b_t,\hat{z}_{t+H}^{(k)},\hat{b}_{t+H}^{(k)},
    A_{t,H}^{(k)},q_t,\ell,H,u^{(k)}),
\end{aligned}
\end{equation}
which is combined with the other score components in Eq.~\eqref{eq:final_action_value} to obtain $J^{(k)}$. The executed candidate is selected by
\begin{equation}
    k^\star=\arg\max_{k=1,\ldots,K}J^{(k)}.
\end{equation}
Thus, action generation is reinforced by predicted action effects rather than
by imitation likelihood alone.

We visualize this mechanism on the RLBench \textsc{Place Cups} task.  The two
rollouts are generated from the same seed, variation, and episode index.  The
selected branch uses the unshifted dense waypoint action and succeeds after 208
steps.  The rejected branch is a controlled wrong-place counterfactual: it uses
the same dense waypoint controller, but shifts the placement target by
$0.16\,\mathrm{m}$ along the negative $y$ direction.  This branch actively moves
the cup to an incorrect location and times out after 280 steps.  At the branch
state ($t=179$), we score the selected action and the same-phase wrong-place
action at the successful branch state; the downstream outcome of the rejected
candidate is shown using its corresponding real wrong-place rollout.

For this RLBench diagnostic, the reported score combines the logged success,
dense-reward, and progress components:
\begin{equation}
    J_{\mathrm{log}}^{(k)}
    =
    \frac{
    s_{\mathrm{succ}}^{(k)}
    +0.25s_{\mathrm{rew}}^{(k)}
    +0.25s_{\mathrm{prog}}^{(k)}}{1.5}.
\end{equation}
This is the reported diagnostic score used to compare the two branch candidates
in Table~\ref{tab:app-wm-eval-action-scores}. The final RoboAct-WorldVLA action
value is defined by Eq.~\eqref{eq:final_action_value}:
\begin{equation}
J^{(k)} =
s_{\omega}^{(k)}
+ \lambda_{\mathrm{sem}}\tilde{\Delta}_{\mathrm{sem}}^{(k)}
+ \lambda_{\mathrm{feas}}s_{\mathrm{feas}}^{(k)}
- \lambda_u u^{(k)}
- \lambda_c C(A_t^{(k)}).
\end{equation}
We also report a geometric cup-placement error predicted by the rollout world
model as an interpretable consequence diagnostic.  Lower predicted and realized
cup error indicates that the candidate is moving the system toward the
language-specified goal.

\begin{table*}[t]
\centering
\small
\setlength{\tabcolsep}{5pt}
\caption{
Action-value scores and world-model diagnostics at the branch state
($t=179$).  Higher evaluator scores are better; lower cup-placement error is
better.  The selected action has a higher logged action value
$J_{\mathrm{log}}$, and the world-model rollout predicts a lower 20-step cup
error for this candidate.  The realized selected branch succeeds, whereas the
rejected branch places the cup at a shifted wrong location and keeps a large
residual placement error.
}
\label{tab:app-wm-eval-action-scores}
\begin{tabular}{lcccccccc}
\toprule
Candidate &
$s_{\mathrm{succ}}$ &
$s_{\mathrm{rew}}$ &
$s_{\mathrm{prog}}$ &
$J_{\mathrm{log}}$ &
WM $h{=}1$ &
WM $h{=}20$ &
Actual $+20$ &
Final \\
\midrule
Selected action
& 0.9433 & 0.6152 & 0.4126 & 0.8001
& 0.0479 & 0.0849 & 0.0064 & 0.0129 \\
Rejected action
& 0.9423 & 0.5897 & 0.4088 & 0.7946
& 0.0478 & 0.0872 & 0.1606 & 0.1876 \\
\bottomrule
\end{tabular}
\end{table*}

\begin{figure*}[t]
\centering
\includegraphics[width=\textwidth]{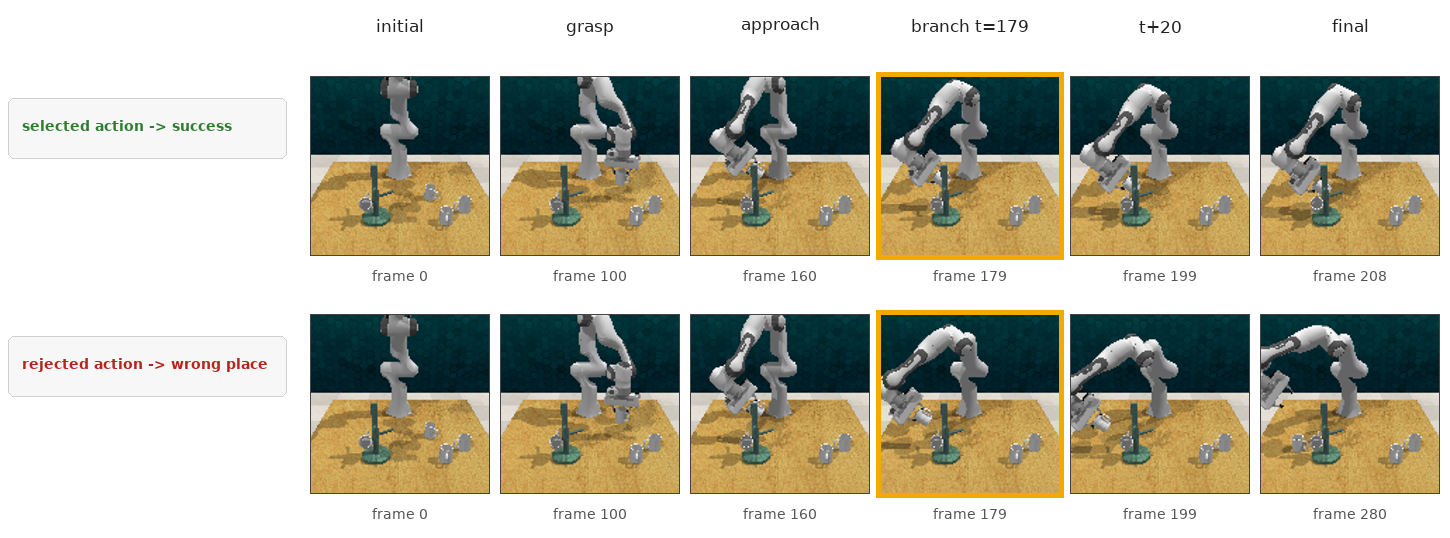}
\caption{
External-view keyframes for the selected and rejected branches.  The yellow
outline marks the decision state at $t=179$.  Selecting the candidate with
higher $J_{\mathrm{log}}$ and lower predicted rollout error moves the trajectory
toward the cup stand and completes the placement.  The rejected candidate
actively moves toward a shifted target and leaves the cup at an incorrect
location.
}
\label{fig:app-wm-eval-front-keyframes}
\end{figure*}

\begin{figure*}[t]
\centering
\includegraphics[width=\textwidth]{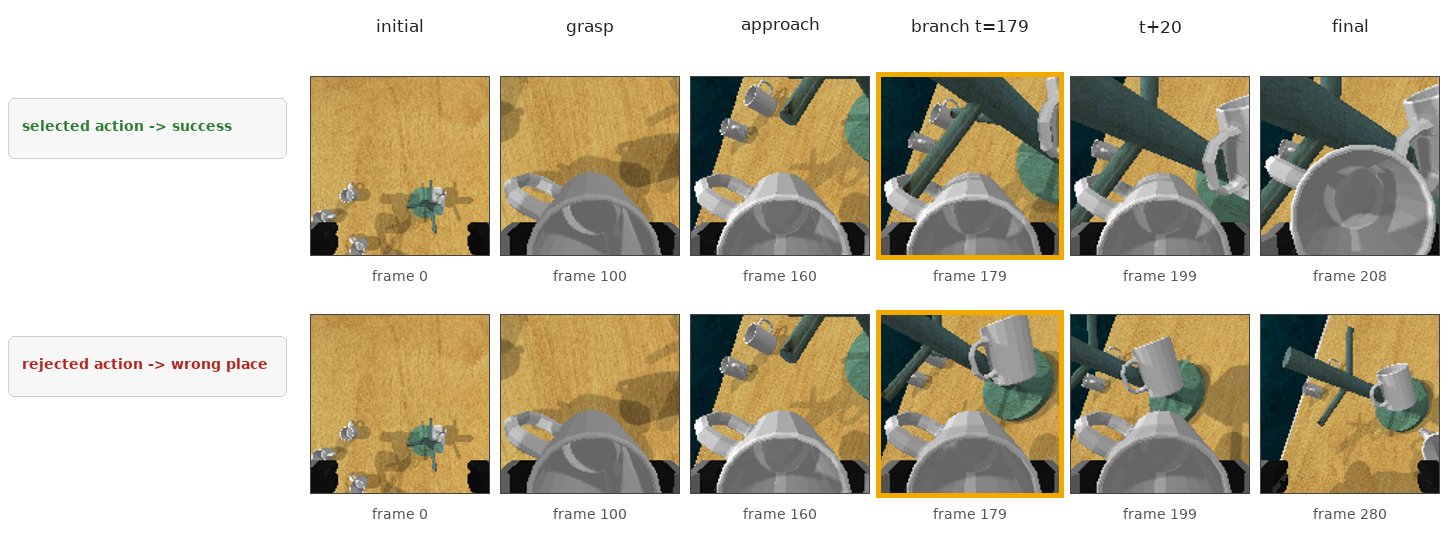}
\caption{
Wrist-view keyframes for the same selected and rejected branches.  The wrist
view makes the wrong-place outcome visually explicit: the rejected branch carries
the cup away from the holder instead of seating it on the stand.
}
\label{fig:app-wm-eval-wrist-keyframes}
\end{figure*}

\begin{figure*}[t]
\centering
\begin{minipage}[t]{0.49\textwidth}
\centering
\includegraphics[width=\linewidth]{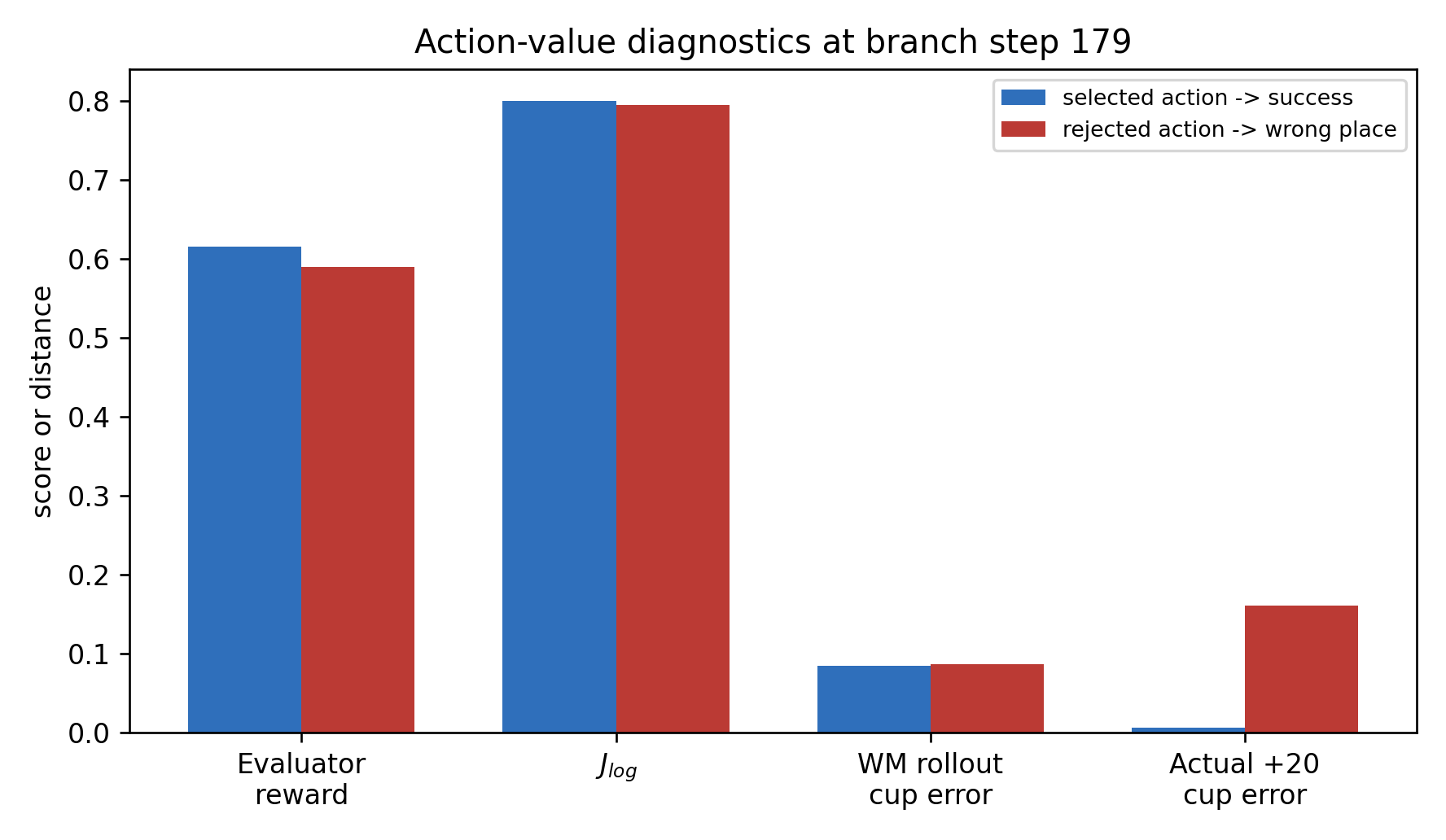}\\[-0.4em]
\textbf{(a)} Logged score components and $J_{\mathrm{log}}$.
\end{minipage}
\hfill
\begin{minipage}[t]{0.49\textwidth}
\centering
\includegraphics[width=\linewidth]{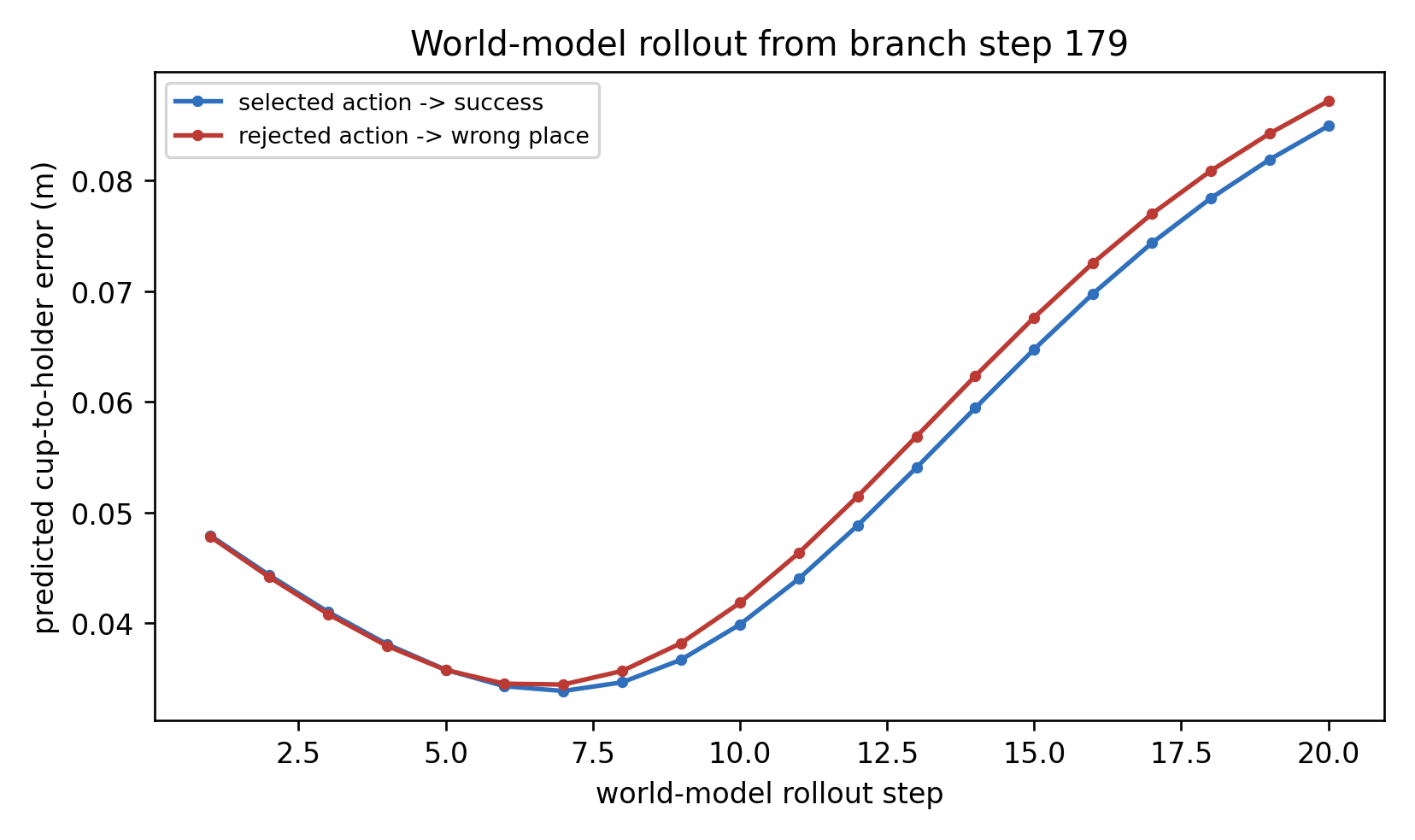}\\[-0.4em]
\textbf{(b)} World-model predicted cup error over a 20-step rollout.
\end{minipage}
\caption{
Branch diagnostics used to explain the action choice.  The evaluator assigns a
higher logged action value to the selected candidate, and the world model
predicts a lower 20-step placement error.  The realized wrong-place
rollout then confirms that the rejected branch quickly diverges from the target
placement.
}
\label{fig:app-wm-eval-branch-diagnostics}
\end{figure*}

\begin{figure*}[t]
\centering
\includegraphics[width=0.82\textwidth]{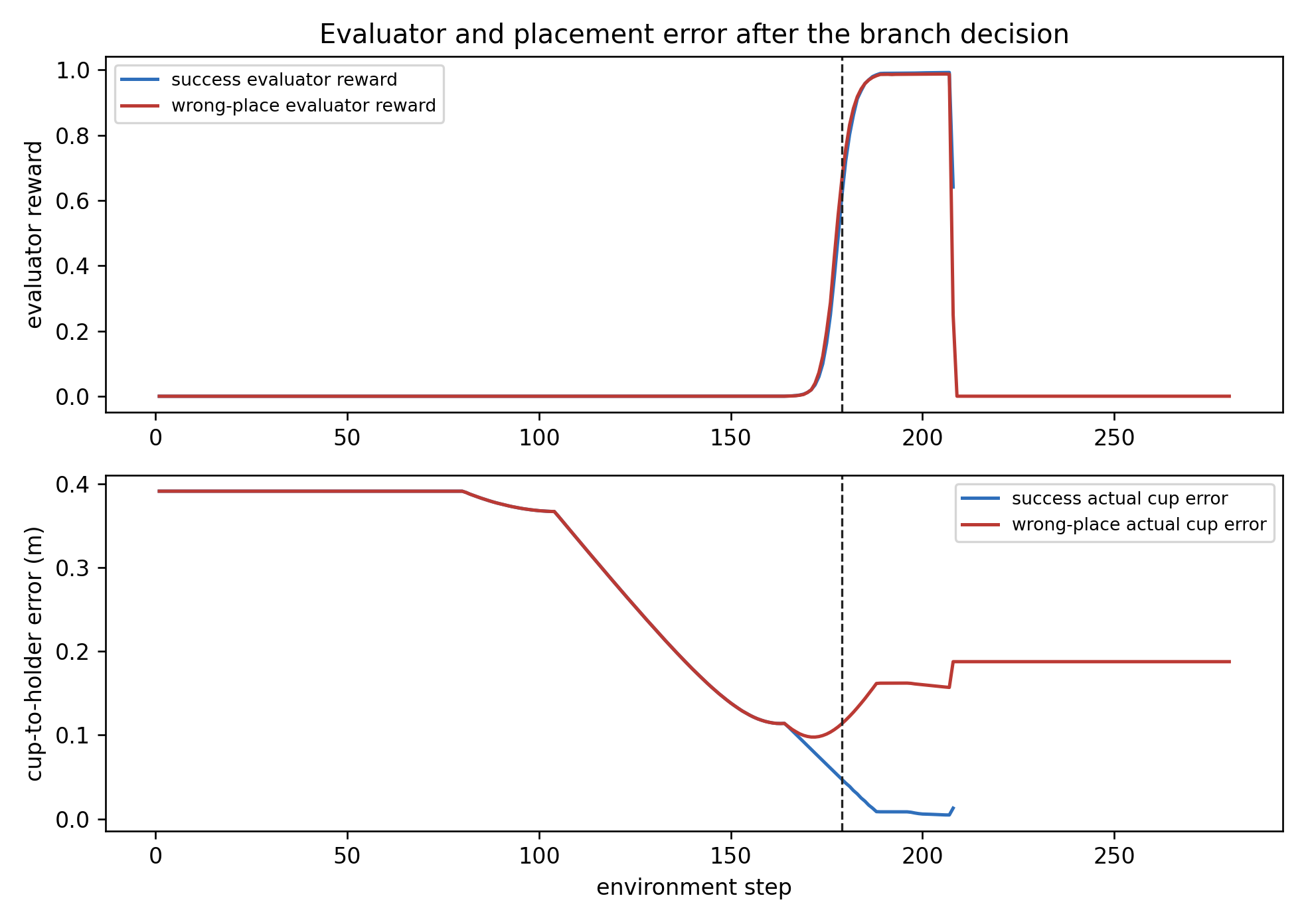}
\caption{
Evaluator reward and geometric cup-placement error along the realized
trajectories.  The selected branch reaches low final cup error and high late
evaluator reward.  The wrong-place branch keeps a large residual placement
error and receives a near-zero late evaluator reward.
}
\label{fig:app-wm-eval-trajectory-diagnostics}
\end{figure*}

This example illustrates candidate evaluation in RoboAct-WorldVLA.  The generator produces locally plausible candidates, the
world model predicts their latent and geometric consequences, and the evaluator
assigns a higher action value to the candidate whose predicted future better
matches the task direction.  The resulting action choice moves the robot onto a
successful trajectory, while the rejected candidate produces an active but
incorrect placement.

\section{Real-World Experimental Setup}
\label{app:real_world_setup}

\paragraph{JAKA platform.} We conduct real-world experiments on a dual-arm JAKA K-1 humanoid manipulation platform.
The system consists of two 7-DoF robotic arms, each with a 3\,kg payload and a 760\,mm reach.
Each arm is equipped with a VI-H six-axis force--torque sensor and an AG-105-145 electric parallel gripper.
For visual perception, we use an Orbbec Gemini336L RGB-D camera as the external camera to observe the drawer and tabletop workspace.
In addition, two wrist-mounted Logitech C922 Pro Stream Webcams are installed on the left and right arms to provide close-range views for manipulation.

\begin{table}[h]
\centering
\caption{Hardware configuration of the real-world dual-arm experimental platform.}
\label{tab:real_world_hardware}
\scriptsize
\setlength{\tabcolsep}{4pt}
\begin{tabular}{ll}
\toprule
\textbf{Component} & \textbf{Specification} \\
\midrule
Robot platform & JAKA K-1 humanoid dual-arm platform \\
Manipulators & $2\times$ 7-DoF arms, 3\,kg payload, 760\,mm reach \\
Force--torque sensing & VI-H six-axis force--torque sensor \\
End effector & AG-105-145 electric parallel gripper \\
External camera & Orbbec Gemini336L RGB-D camera \\
Wrist cameras & $2\times$ Logitech C922 Pro Stream Webcam \\
Workspace & Drawer and tabletop manipulation setup \\
\bottomrule
\end{tabular}
\end{table}

\paragraph{NexArm platform and data collection.}
We use the ESP32 version of NexArm, with five actuated motion joints and one gripper opening/closing channel. The arm uses bus servos and an ESP32--AT32F421 dual-controller system. A wrist-mounted USB RGB camera and an external USB RGB camera each capture images at $640\times480$ resolution. The arm communicates with the host computer through a 1\,Mbps USB serial connection. Joint positions and both image streams are recorded at a software sampling rate of 20\,Hz. The recorded state and action each have six channels: five motion joints and the gripper. The 20\,Hz rate refers to software data acquisition.

The task set includes placing specified fruit or vegetables into a basket, stacking blocks, pushing a block into a specified region, and hanging a cup. The selected recordings illustrate peanut placement into a target container, green-block stacking, pushing a yellow block into a yellow region, and cup hanging.

\section{Qualitative Visualization Results}
\label{app:qualitative_results}

This section presents qualitative manipulation sequences on RLBench, ManiSkill3, JAKA, and NexArm. In each composite figure, task sequences are arranged in rows and key frames progress from left to right.

\clearpage
\subsection{RLBench Qualitative Results}
\label{app:rlbench_qualitative}

\begin{figure}[H]
    \centering
    \includegraphics[
        width=\textwidth,
        height=0.76\textheight,
        keepaspectratio
    ]{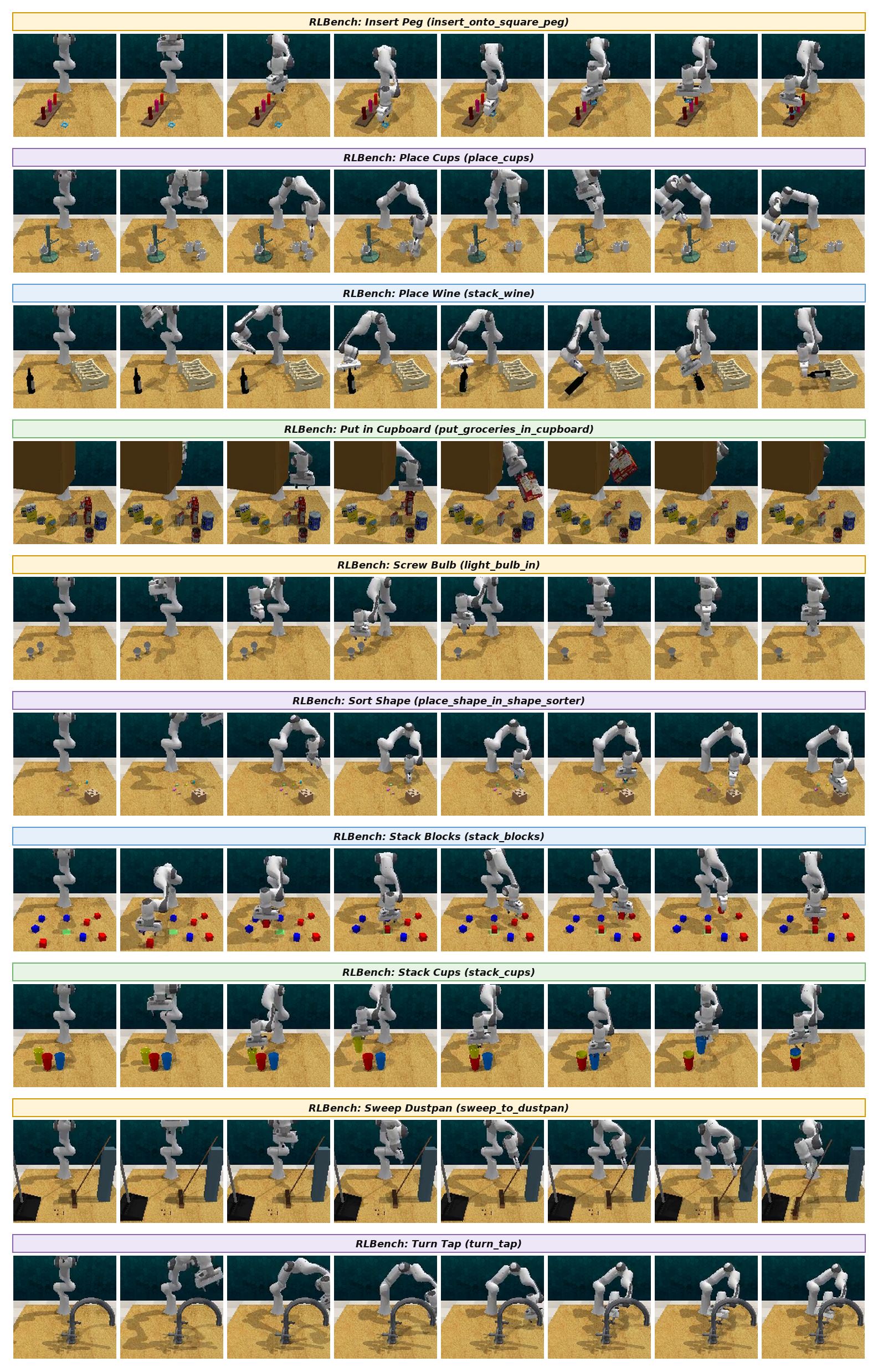}
    \caption{
    Qualitative visualization results on RLBench. RoboAct-WorldVLA maintains stable closed-loop behavior across diverse tasks involving insertion, placement, stacking, sorting, sweeping, and articulated-object manipulation.
    }
    \label{fig:app_rlbench_qualitative}
\end{figure}

Figure~\ref{fig:app_rlbench_qualitative} shows representative rollout visualizations on RLBench. Each row corresponds to a different task, and the frames from left to right illustrate the execution process from the initial state to task completion. The examples cover precision insertion, object placement, stacking, sorting, articulated-object manipulation, and long-horizon manipulation. These qualitative results show that RoboAct-WorldVLA can generate actions that progressively move the scene toward the language-specified goal.

\clearpage
\subsection{ManiSkill3 Qualitative Results}
\label{app:maniskill3_qualitative}

\begin{figure}[H]
    \centering
    \includegraphics[
        width=\textwidth,
        height=0.92\textheight,
        keepaspectratio
    ]{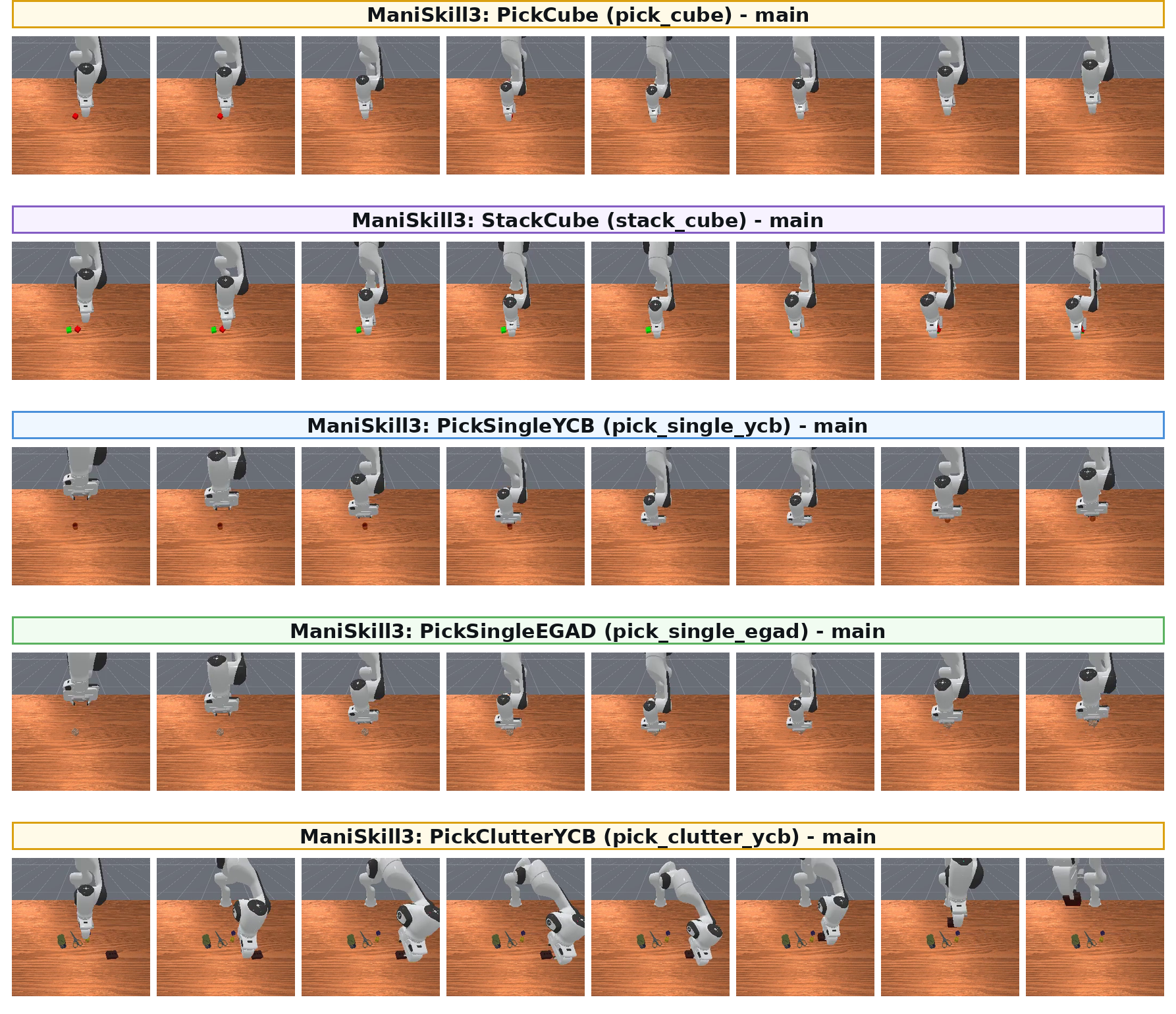}
    \caption{
    Qualitative visualization results on ManiSkill3. The results illustrate that the proposed latent world-model-guided evaluation helps select actions with better predicted task progress across object-level and scene-level variations.
    }
    \label{fig:app_maniskill3_qualitative}
\end{figure}

Figure~\ref{fig:app_maniskill3_qualitative} presents qualitative rollout visualizations on ManiSkill3. Following the same format, each row shows one task trajectory and each column corresponds to a key execution frame. These examples demonstrate that RoboAct-WorldVLA can serve as a consequence-aware decision layer for different VLA action generators, improving action selection in object picking, stacking, and cluttered manipulation scenarios.

\clearpage
\subsection{JAKA Real-World Qualitative Results}
\label{app:real_world_qualitative}

\begin{figure}[H]
    \centering
    \includegraphics[
        width=\textwidth,
        height=0.92\textheight,
        keepaspectratio
    ]{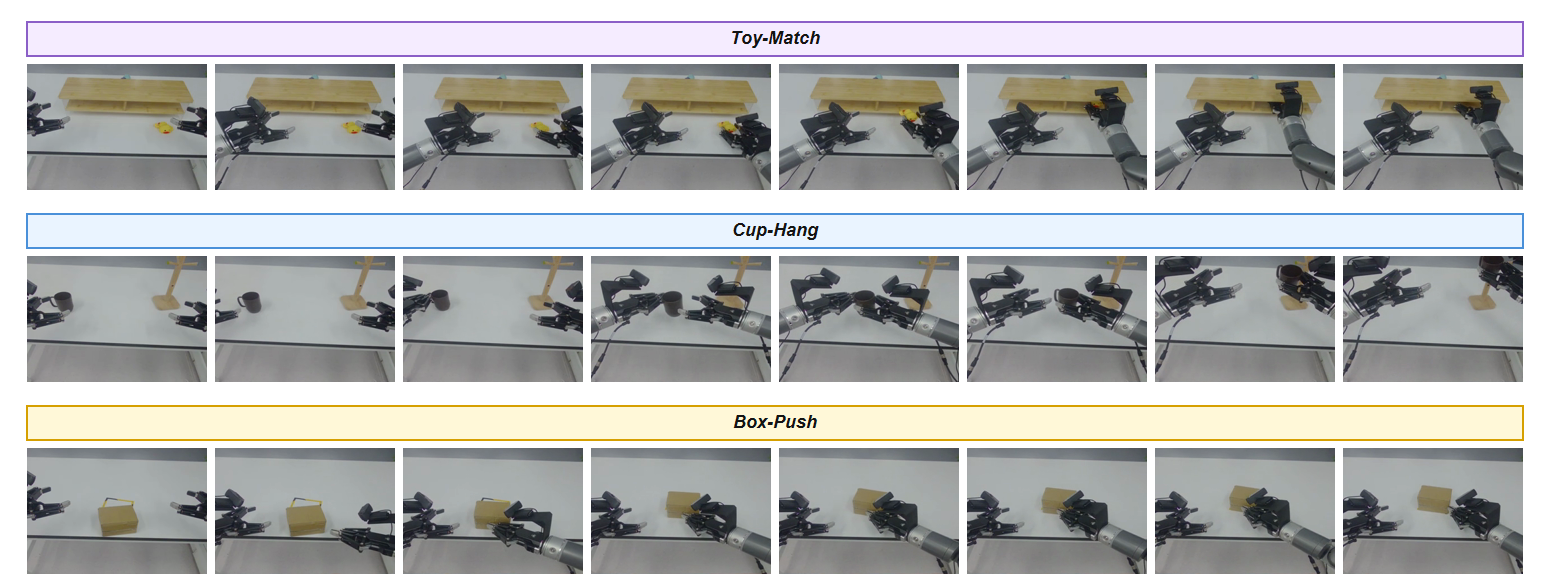}
    \caption{
    JAKA real-world rollouts for Toy-Match, Cup-Hang, and Box-Push. Frames progress from left to right within each task.
    }
    \label{fig:app_real_world_qualitative}
\end{figure}

Figure~\ref{fig:app_real_world_qualitative} shows representative JAKA rollouts for Toy-Match, Cup-Hang, and Box-Push. The tasks involve semantic matching, bimanual manipulation, and contact-rich pushing under multi-view observation and continuous end-effector control.

\clearpage
\subsection{NexArm Qualitative Results}
\label{app:nexarm_demonstrations}

\begin{figure}[!ht]
\centering
\includegraphics[width=\textwidth]{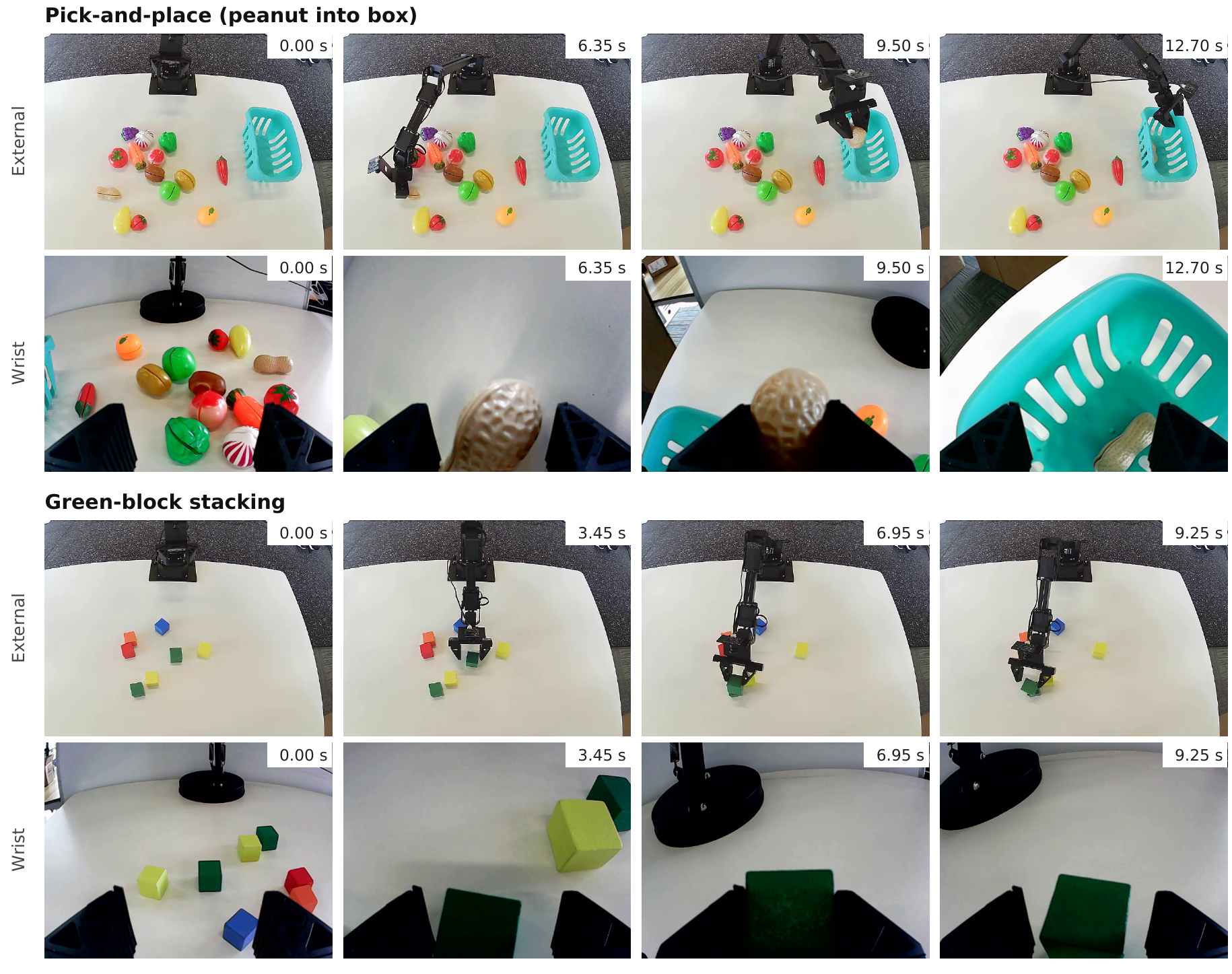}
\caption{\textbf{NexArm placement and stacking.} Four recorded times per task, with external views above and wrist views below.}
\label{fig:app_nexarm_demonstrations}
\end{figure}

\begin{figure}[!ht]
\centering
\includegraphics[width=\textwidth]{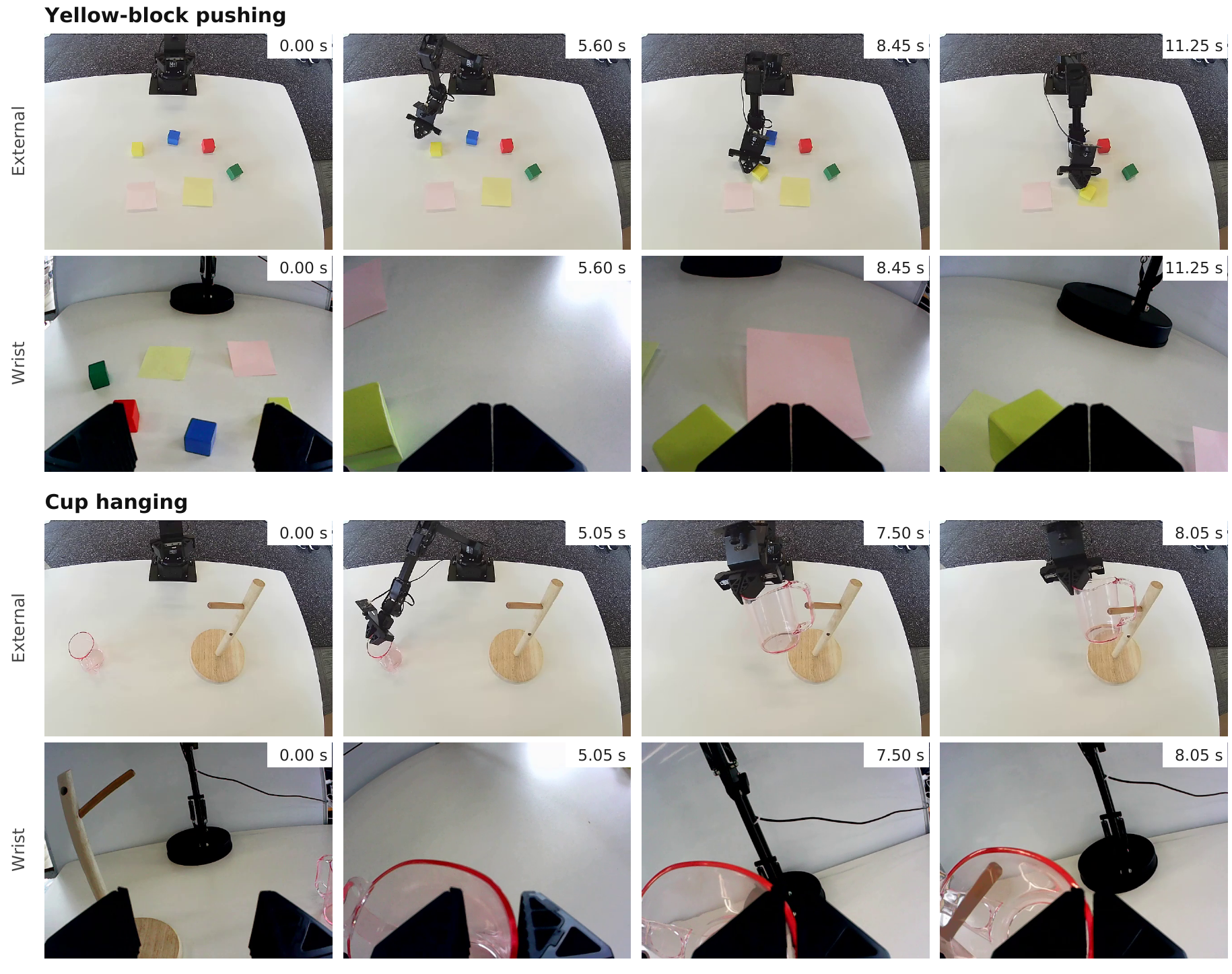}
\caption{\textbf{NexArm pushing and cup hanging.} Four recorded times per task pair external and wrist views. The sequences show the yellow block being pushed into the yellow target region and the cup being grasped, lifted, and hung on the peg.}
\label{fig:app_nexarm_contact}
\end{figure}

Figures~\ref{fig:app_nexarm_demonstrations} and~\ref{fig:app_nexarm_contact} show four NexArm task execution sequences. The illustrated tasks are peanut placement into a box, green-block stacking, pushing a yellow block into a yellow region, and cup hanging. Each task pairs external and wrist views at the same recorded frame indices, with time progressing from left to right.

\clearpage

\FloatBarrier
\section{Limitations}
\label{app:limitations}

RoboAct-WorldVLA still has several limitations. First, it relies on the frozen RoboAct-CLIP latent space; failure modes that are poorly represented in this space, including subtle contact states, force-dependent constraints, and transparent or deformable objects, may be difficult to evaluate. Second, the world model predicts fixed-horizon latent consequences and may miss very long-horizon dependencies or delayed constraints. Third, fixed-budget candidate evaluation improves robustness but adds planning latency, so faster control loops may require early rejection, evaluator distillation, or adaptive compute allocation. Fourth, the evaluator benefits from failed trajectories and counterfactual candidates. Insufficient training data of these types may lead to inaccurate candidate scores, reducing action-selection quality and task success rates.

\end{document}